\pdfoutput=1
\PassOptionsToPackage{table}{xcolor}
\documentclass[10pt,twocolumn,letterpaper]{article}

\usepackage[pagenumbers]{cvpr}
\usepackage{microtype}
\DeclareUnicodeCharacter{03A9}{\ensuremath{\Omega}}

\usepackage{multirow}
\usepackage{colortbl}
\usepackage{bm}

\newcommand{\method}{\textup{\textsc{Surround}}\xspace}
\newcommand{\methodar}{\textup{\textsc{Surround-AR}}\xspace}
\newcommand{\methodthreed}{\mbox{\textup{\textsc{Surround}}-3D}\xspace}

\definecolor{first}{rgb}{1.0, 0.83, 0.3}
\definecolor{second}{rgb}{1.0, 0.93, 0.7}
\newcommand{\first}{\cellcolor{first}}
\newcommand{\second}{\cellcolor{second}}

\newcommand{\parsection}[1]{\vspace{2pt}\noindent\textbf{#1}\xspace}

\definecolor{cvprblue}{rgb}{0.21,0.49,0.74}
\usepackage[pagebackref,breaklinks,colorlinks,allcolors=cvprblue]{hyperref}

\def\confName{CVPR}
\def\confYear{2027}

\title{\texorpdfstring{\method}{Surround}: Camera-Controllable 360° Video Generation \texorpdfstring{\\}{ } from Sparse Views via Persistent 3D Conditioning}

\author{%
Khiem Vuong\textsuperscript{1,2,*} \hspace{0.45em}%
Nikhil Keetha\textsuperscript{1,2} \hspace{0.45em}%
Johannes Sch\"onberger\textsuperscript{2} \hspace{0.45em}%
Lorenzo Bertoni\textsuperscript{2} \hspace{0.45em}%
Christian Richardt\textsuperscript{2} \\
Samuel Rota Bul\`o\textsuperscript{2} \hspace{0.45em}%
Deva Ramanan\textsuperscript{1} \hspace{0.45em}%
Srinivasa Narasimhan\textsuperscript{1} \hspace{0.45em}%
Peter Kontschieder\textsuperscript{2} \hspace{0.45em}%
Peter Hedman\textsuperscript{2} \\[0.4em]
\textsuperscript{1}Carnegie Mellon University \qquad \textsuperscript{2}Meta Reality Labs \\[0.3em]
{\small\url{https://facebookresearch.github.io/surround/}}
}

\begin{document}

\twocolumn[{
\renewcommand\twocolumn[1][]{#1}%
\maketitle
    \vspace{-0.3in}
    \centering
    \captionsetup{type=figure}
    \includegraphics[width=\textwidth]{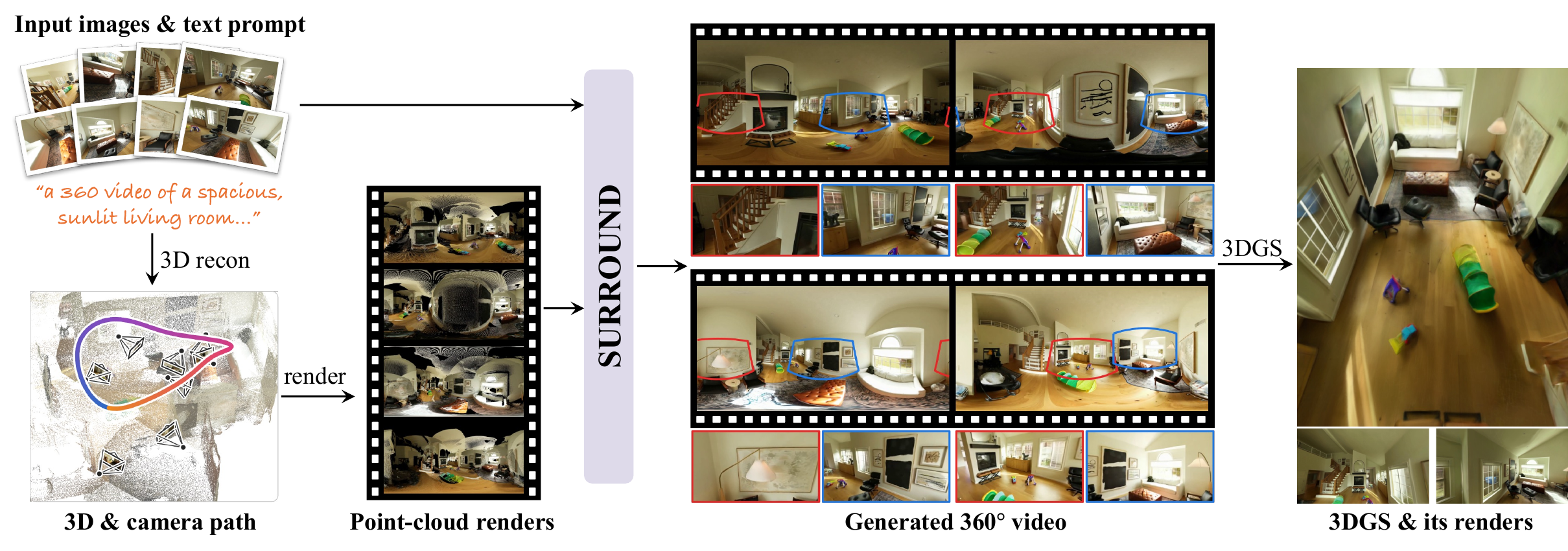}
    \vspace{-0.3in}
    \captionof{figure}{\textbf{\method} generates camera-controllable 360° video from unordered perspective images and a text description by fine-tuning a pretrained video diffusion model with minimal changes.
    Given one or more input views of a scene, we reconstruct a 3D point cloud and render it into panoramas along a user-defined camera path, which does not need to pass through the input views.
    Guided by these renders and the input perspective images, \method generates a 360° video that completes the regions missing from the renders and stays consistent with the input views.
    Finally, we show that the generated 360° video can be reconstructed into a high-fidelity 3DGS scene.}
    \label{fig:teaser}
    \vspace{0.3cm}
}]

{\renewcommand{\thefootnote}{*}\footnotetext{Work done during an internship at Meta.}}

\begin{abstract}
Generating camera-controllable 360° video from a few perspective images enables immersive exploration of real-world scenes.
Existing novel-view synthesis (NVS) methods often combine 3D reconstruction with video diffusion priors, but generate perspective videos with a narrow field of view.
Current 360° generative models either perform only panoramic outpainting or require a panorama as input, so they cannot use multiple unordered perspective images.
We propose \method, which generates camera-controllable 360° video from one or more unordered perspective images by fine-tuning a pretrained video diffusion model with minimal changes.
Like recent perspective methods, \method conditions on point-cloud renders instead of Pl\"ucker rays for more accurate camera control with less post-training.
Perspective renders become empty when the camera leaves the input field of view, but 360° renders tend to keep the reconstructed points in view and thus continue to guide \method.
As the renders are sparse and lack appearance detail, \method also takes the input images as context.
We further distill \method into a few-step autoregressive generator that streams long 360° video at up to 6.8 frames per second.
\method outperforms perspective NVS methods as well as a perspective version of itself, and produces temporally consistent videos.
We attribute these gains to generating the whole scene at once.
It also surpasses existing 360° generative methods in video quality and camera control, and its videos yield better 3D Gaussian Splatting reconstructions than those of perspective methods.
\end{abstract}

\section{Introduction}
\label{sec:intro}

High-quality novel-view synthesis (NVS) is important to AR/VR and physical simulation, where users or robots can freely explore and interact with immersive environments.
Given dense captures, neural reconstruction methods such as NeRF \cite{mildenhall2020nerf} and 3DGS \cite{kerbl2023gaussians} can now build such environments reliably.
This becomes much more challenging for everyday captures, such as a few phone snapshots or Internet photos, which are usually sparse and unordered.
Unobserved regions must then be generated, and the resulting scene must remain spatially and semantically coherent.

A common paradigm therefore combines the generative priors of image or video models with explicit 3D reconstruction and camera control \cite{wu2024reconfusion, gao2024cat3d, YuXYHLHGWST2026, ren2025gen3c, wu2025difix3d, vuong2026fixanything, LutioFCZWRSTGT2026, ChenJYYCLYXGX2026}.
These methods, however, generate perspective views, which capture only a narrow field of view at a time and lack global spatial context.
Our central hypothesis is that 360° video is a better output than perspective video when such immersive and 3D-consistent NVS is required, as it lets the model reason about and generate the whole scene at once.

Interest in 360° generative models is growing \cite{ZhangHHCLDH2025, ChoiCKJCSK2026, xia2025panowan, hunyuanworld2025}, but existing models are not designed for sparse perspective captures.
Methods that lift perspective images or videos to 360° \cite{TanYWHGLL2025, xie2025videopanda, LuoWFSM2025, WuWTFBS2026, LiWLZDGXS2026} only outpaint the missing field of view, without 6-DoF camera control.
Camera-controlled 360° video generation methods start from a panorama, which is either given \cite{LiuLLYWSHTZXSH2026, LiZZZFLJDYQ2026, ChenCTLWLZPHGLWR2026} or outpainted from a single perspective image \cite{yang2025matrix3d, sun2026abot}.
They therefore cannot use multiple sparse, unordered perspective images, and their camera path must pass through the input panorama.

\begin{figure*}[t]
    \centering
    \includegraphics[width=\textwidth]{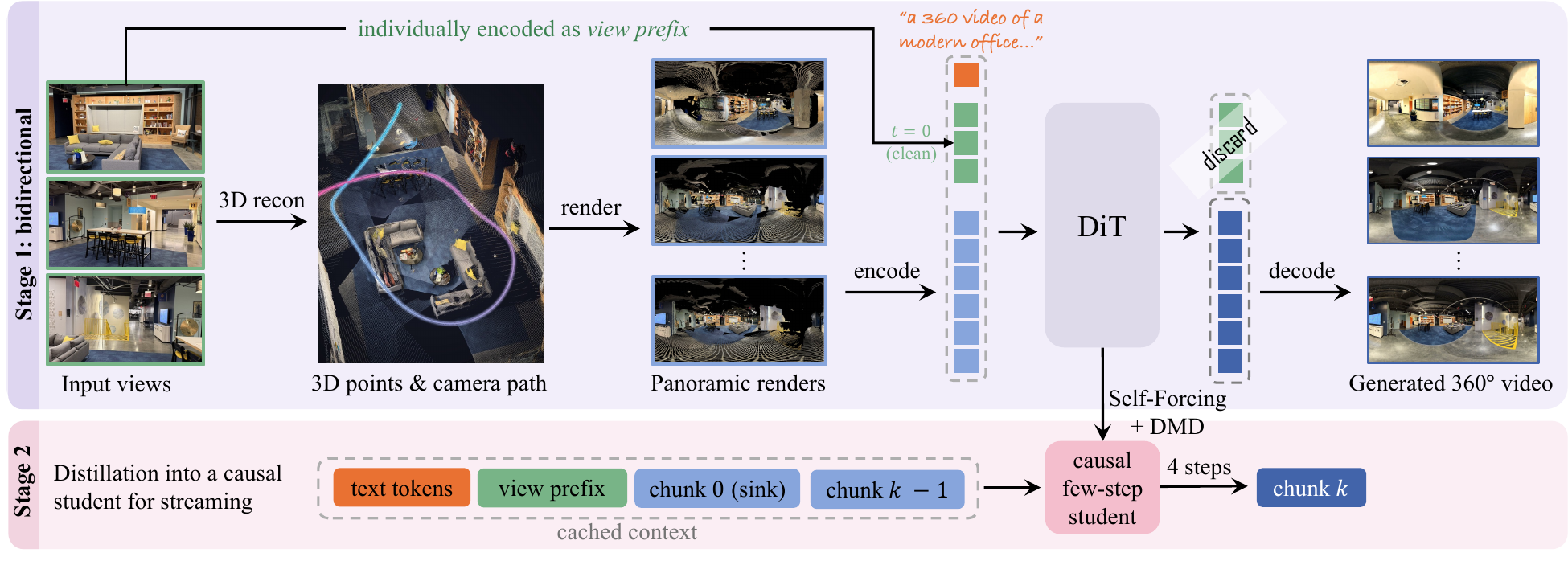}
    \vspace{-0.25in}
    \caption{\textbf{Overview of \method.}
    Given unordered perspective images as input, \method generates a 360° video along the camera path.
    \emph{Stage 1:} we reconstruct a point cloud from the input views with a feed-forward 3D reconstruction model and render it into panoramas along the camera path.
    These renders control the camera and convey the coarse scene geometry, but they lack appearance detail.
    We therefore also encode each input view individually into the view prefix, which serves as appearance context.
    \emph{Stage 2:} for streaming, we distill the bidirectional model into a few-step causal student with Self Forcing and DMD.
    The student generates the video chunk by chunk, attending only to a fixed-size cache of the text prompt, the view prefix, the first chunk, and the previous chunk.}
    \label{fig:overview}
    \vspace{-0.1in}
\end{figure*}

We present \method (\cref{fig:teaser,fig:overview}), which fine-tunes a pretrained video diffusion model with minimal changes to generate camera-controllable 360° video from one or more unordered perspective images.
To guide the generation, we explicitly reconstruct a 3D point cloud from the input images with a feed-forward model \cite{keetha2026mapanything} and render it into equirectangular panoramas along the camera path.
Such renders allow more accurate camera control \cite{vuong2026fixanything, YuXYHLHGWST2026, cao2025uni3c} than Pl\"ucker rays \cite{HeXGWDLY2025, ZhouGVVYBTRJ2025}, but in perspective methods they become mostly empty when the camera leaves the input field of view.
In contrast, 360° renders tend to keep the reconstructed points in view and thus continue to guide \method along such camera paths.
As the renders still contain holes, lack appearance detail, and carry reconstruction errors, we also add the input images to the context of the model as prefix tokens.
\method thus relies on the renders for geometry and on the images for appearance.

To generate long videos efficiently, we further distill \method into a few-step causal autoregressive generator.
We argue that the panoramic output also serves as a natural memory: since each 360° frame shows the whole scene around the camera, the generator can rely on its recent frames instead of the retrieval mechanisms of perspective streaming models \cite{xiao2025worldmem, yu2025contextasmemory, li2025vmem}.
The generated 360° videos can also be reconstructed into explicit 3D scenes \cite{JangMKKRK2022, kerbl2023gaussians}.

Despite its simplicity, \method outperforms state-of-the-art perspective NVS methods as well as a perspective version of itself with the same backbone and training data.
We attribute these gains to generating the whole scene at once.
Compared with existing 360° video generation methods, it generates higher-quality videos that closely follow the camera path, even when the path does not pass through the input panorama.

In summary, our contributions are as follows:
\begin{itemize}
    \item \method, a framework that generates camera-controllable 360° video from unordered perspective images, using a flexible conditioning scheme that combines panoramic point-cloud renders with the input perspective images as context.
    \item Controlled comparisons showing that, with the same backbone and training data, 360° video is a better output than perspective video for sparse-view NVS.
    \item Two applications of \method: 1) streamable long 360° video (1920$\times$960) at up to 6.8 frames per second via a few-step autoregressive model, and 2) higher-quality 3DGS reconstructions than those from perspective videos, thanks to the global consistency and coverage of the generated 360° videos.
\end{itemize}

\section{Related Work}
\label{sec:related}

\parsection{Novel-view synthesis from sparse views.}
NeRF \cite{mildenhall2020nerf} and 3DGS \cite{kerbl2023gaussians} render photorealistic novel views from dense captures, but their quality degrades quickly with sparse input views.
A growing line of research therefore combines 3D reconstruction with generative priors.
Early approaches distill novel views from diffusion models into the 3D representation \cite{wu2024reconfusion, gao2024cat3d, liu2024gsenhancer, wu2025difix3d, wu2025genfusion, fischer2025flowr, WeberMKAZKR2026}, or generate 3D Gaussians directly \cite{ShabaHWLRLDLVRTZK2026}.
More recent approaches build on video diffusion models \cite{blattmann2023svd, yang2025cogvideox, kong2024hunyuanvideo} and generate novel views as a video along a camera path \cite{YuXYHLHGWST2026, ren2025gen3c, ZhouGVVYBTRJ2025, vuong2026fixanything, LutioFCZWRSTGT2026, ChenJYYCLYXGX2026}.
Camera control is added to these pretrained models through learned camera embeddings, such as camera extrinsics \cite{wang2024motionctrl}, per-pixel Pl\"ucker rays \cite{HeXGWDLY2025, xu2024camco, bahmani2025vd3d, bahmani2025ac3d, ZhouGVVYBTRJ2025}, or relative camera encodings in attention \cite{li2025prope, ZhangLWCGPC2026}.
Many methods instead render a 3D reconstruction of the input views along the camera path and condition on these renders \cite{YuXYHLHGWST2026, ren2025gen3c, YuHXS2025, cao2025uni3c, lin2026vista4d, vuong2026fixanything}.
The renders provide explicit geometric guidance and more accurate camera control than camera embeddings \cite{vuong2026fixanything, YuXYHLHGWST2026, cao2025uni3c}.

AnyRecon \cite{ChenJYYCLYXGX2026} and ArtiFixer \cite{LutioFCZWRSTGT2026} apply this approach to sparse perspective images, giving the camera path and the scene geometry to a video diffusion model.
Both, however, generate only perspective views with a narrow field of view.
\method also combines such renders (for camera control) with the sparse input views (for appearance), but it generates 360° video, which enables an immersive experience.
The generated 360° videos can also be reconstructed into 3DGS scenes of higher quality than those from perspective methods such as ArtiFixer (\cref{sec:exp-3dgs}).

\parsection{360° image and video generation.}
Panorama generation methods adapt image diffusion models to equirectangular or cubemap images \cite{tang2023mvdiffusion, zhang2024panfusion, ye2024diffpano, KalisOMHST2025}.
Captured \cite{BerteYLR2020, ReyArR2025} and generated \cite{ZhouFXCCBYWK2024, YangTZWWLL2025, paliwal2025panodreamer, hunyuanworld2025} panoramas serve as starting points for immersive 3D scenes.
Other methods generate 360° videos from text, an image, or a panorama \cite{wang2024_360dvd, LiPYXZZLKWTF2025, liu2025dynamicscaler, xia2025panowan, zhou2025holotime, FangZLLZCZ2025}, and such videos have been used to build 3D scenes \cite{ZhangHHCLDH2025, wang2026rein3d}.
Given a perspective image or video, panoramic outpainting methods fill in the rest of the 360° view \cite{TanYWHGLL2025, xie2025videopanda, LuoWFSM2025, WuWTFBS2026, LiWLZDGXS2026}.
Camera-controlled 360° video generation methods, on the other hand, control the camera through camera embeddings \cite{ji2025campvg, tan2026mugen, LiuLLYWSHTZXSH2026, LiZZZFLJDYQ2026}, optical flow \cite{zhang2026panflow}, or 3D renders \cite{yang2025matrix3d, wang2025evoworld, ChenCTLWLZPHGLWR2026}.
Since these methods start from a single panorama, either given \cite{LiuLLYWSHTZXSH2026, LiZZZFLJDYQ2026, ChenCTLWLZPHGLWR2026} or outpainted from one perspective image \cite{yang2025matrix3d, sun2026abot}, they cannot use multiple unordered perspective images, and their camera path must pass through the input panorama.
\method combines the best of both worlds: like outpainting models, it takes perspective images as input, and like camera-controlled models, it generates 360° video with 6-DoF camera control.

\parsection{Autoregressive video generation and memory.}
Autoregressive video models generate a video chunk by chunk with block-causal attention \cite{chen2024diffusionforcing, yin2025causvid, teng2025magi, chen2025skyreels, zhang2025framepack}, so they can stream videos of arbitrary length.
CausVid \cite{yin2025causvid} distills a bidirectional teacher into a few-step causal student with distribution matching distillation (DMD) \cite{yin2024dmd, yin2024dmd2}.
To limit error accumulation over long videos, Self Forcing \cite{huang2025selfforcing} and its follow-ups \cite{cui2025selfforcingpp, liu2025rollingforcing, yang2025longlive} further train the student on its own rollouts.
To stay consistent on revisits, other methods retrieve relevant past perspective frames as memory \cite{xiao2025worldmem, yu2025contextasmemory, li2025vmem}.
ArtiFixer \cite{LutioFCZWRSTGT2026} applies the Self Forcing recipe to novel-view synthesis, and OmniRoam \cite{LiuLLYWSHTZXSH2026} applies it to panoramic video.
In concurrent work, AlayaVista \cite{TanZLWLZ2026} and SPW-Nav \cite{liu2026spwnav} stream panoramic video autoregressively, and World Observer \cite{ChoiCKJCSK2026} generates panoramic observers alongside a perspective view.
These panoramic models, however, start from a single panorama or image.
\method instead takes unordered perspective images as input, and its autoregressive version streams 360° video.
Since each 360° frame is a holistic representation of the scene around the camera, \method stays consistent over long videos with a simple fixed-size cache instead of complex retrieval mechanisms.

\section{Method}
\label{sec:method}

\method generates camera-controllable 360° video from unordered perspective images (\cref{fig:overview}).
It builds on a pretrained video diffusion model, which we fine-tune with two simple changes.
First, for camera control, we condition on panoramic renders of a point cloud reconstructed from the input views (\cref{sec:render}).
Second, to provide the appearance and texture that the point-cloud renders cannot convey, we also incorporate the input views into the context of the model as prefix tokens (\cref{sec:prefix}).
We describe how we build training data from 360° videos in \cref{sec:data} and how we distill the model into a streaming model in \cref{sec:ar}.

\parsection{Video diffusion model.}
As in ArtiFixer \cite{LutioFCZWRSTGT2026}, we start from a pretrained DiT-based \cite{peebles2023dit} video diffusion model \cite{nvidia2026cosmos3}.
We fine-tune it on 360° videos with the flow-matching objective \cite{lipman2023flow, liu2023rectified}.
Given the latents $\mathbf{z}_0$ of a training video, we sample noise $\boldsymbol{\epsilon} \sim \mathcal{N}(\mathbf{0}, \mathbf{I})$ and a noise level $t \in [0, 1]$, and form the noisy latents $\mathbf{z}_t = (1 - t)\,\mathbf{z}_0 + t\,\boldsymbol{\epsilon}$.
The transformer $\mathbf{v}_\theta$ learns to predict the velocity $\boldsymbol{\epsilon} - \mathbf{z}_0$:
\begin{equation}
    \mathcal{L} = \mathbb{E}_{\mathbf{z}_0, \boldsymbol{\epsilon}, t}\left[\left\| \boldsymbol{\epsilon} - \mathbf{z}_0 - \mathbf{v}_\theta(\mathbf{z}_t, t, \mathbf{g}, \mathcal{C}) \right\|^2\right],
    \label{eq:loss}
\end{equation}
where $\mathbf{g}$ denotes the point-cloud render latents (\cref{sec:render}) and $\mathcal{C}$ the input views latents (\cref{sec:prefix}).
The model also receives a text prompt (omitted from the notation).

\subsection{Point-Cloud Renders for Camera Control}
\label{sec:render}

For camera control, we first obtain a point cloud of the scene and the camera poses of the input views from a feed-forward 3D reconstruction model \cite{keetha2026mapanything, wang2025vggt}.
Given a user-defined 6-DoF camera path in the coordinate frame of this reconstruction, we render the point cloud into an equirectangular panorama at each camera pose.
The frozen VAE of the video model then encodes these renders into the latents $\mathbf{g}$.
To avoid a wrap-around seam, we apply the circular VAE encoding and decoding of 360Anything \cite{WuWTFBS2026} to all panoramas.
Since these latents are spatially aligned with the noisy video latents $\mathbf{z}_t$, we inject them into the corresponding video tokens (details in the supplementary material).
Although sparse and incomplete, the renders provide strong geometric guidance \cite{ChenJYYCLYXGX2026, LutioFCZWRSTGT2026}, as they convey both the camera motion and the coarse layout of the scene.
For perspective video, prior work has also shown that such renders allow more accurate camera control \cite{vuong2026fixanything, YuXYHLHGWST2026, cao2025uni3c} than camera embeddings such as Pl\"ucker rays \cite{HeXGWDLY2025, ZhouGVVYBTRJ2025}.

\subsection{Input Views as Context}
\label{sec:prefix}

The renders alone, however, lack appearance detail.
They are also limited by the density of the point cloud, and they inherit its reconstruction errors and depth ambiguities.
We therefore also use the input views themselves as context for the model.
Many render-conditioned models use their reference images as the first or last frames of the video \cite{YuXYHLHGWST2026, cao2025uni3c, vuong2026fixanything}.
Since our input views form an unordered set and need not lie on the camera path, we cannot do the same.
Instead, we place their tokens before the video tokens as a view prefix \cite{WuWTFBS2026, ChenJYYCLYXGX2026}.
Every video token can attend to this prefix, so each frame can use the appearance of any input view, regardless of where the view was captured.
We encode each input view separately as one clean latent frame of the view prefix $\mathcal{C}$ \cite{wu2026framecrafter, ChenJYYCLYXGX2026}, and compute the loss in \cref{eq:loss} only on the video tokens.

\subsection{Training Data from 360° Videos}
\label{sec:data}

Training requires triplets of input perspective views, a point cloud, and a 360° video of the same scene along a camera path.
We build these triplets from 6,704 curated, publicly available 360° videos and 600 synthetic indoor scenes (see the supplementary material).
Given a short clip of a 360° video, we project each equirectangular frame onto four overlapping wide-angle views.
Rig-based COLMAP \cite{schoenberger2016colmap} then recovers the 6-DoF camera pose of every frame and sparse point tracks across the clip \cite{SabouJTHBSHTSFSS2026}.
To emulate sparse captures, we crop a random number of perspective input views from the equirectangular frames, choosing views with at least 15\% covisibility.
From these crops and their camera poses, MapAnything \cite{keetha2026mapanything} reconstructs a dense point cloud.
Finally, we sample a target segment of the same clip, independently of the input views, and render the point cloud along its camera path.
We also caption each clip with Gemma 4 \cite{gemma4_2026}.
We give more details in the supplementary material.

\subsection{Autoregressive Distillation}
\label{sec:ar}

To generate long videos efficiently, we follow ArtiFixer \cite{LutioFCZWRSTGT2026} and distill the bidirectional model into a few-step causal autoregressive model.
We initialize the causal model from the bidirectional model and fine-tune it with block-causal attention.
As in Diffusion Forcing \cite{chen2024diffusionforcing}, each chunk of latent frames receives an independent noise level.
To reduce exposure bias, we then train the causal model on its own chunk-by-chunk rollouts with Self Forcing \cite{huang2025selfforcing} and DMD \cite{yin2024dmd, yin2024dmd2}, using the bidirectional model as the teacher.
Each chunk is conditioned on its point-cloud renders and attends to a KV cache of the text prompt, the view prefix, the previous chunk, and the first chunk.
The first chunk acts as an attention sink \cite{xiao2024streamingllm}.
Long-horizon training \cite{yang2025longlive} could further limit error accumulation.
In practice, however, we find the renders and view prefix sufficient, as each chunk already covers the full 360° scene.
We thus train on clips of the same length as for the bidirectional model and observe that this window is enough to produce consistent rollouts beyond the training length.

\begin{table*}[t]
\centering
\caption{\textbf{\method outperforms perspective methods on sparse-view NVS, even when evaluated on perspective views.} We compare perspective views extracted from \method's 360° videos with outputs from perspective NVS baselines.
\method achieves the best results on almost all metrics, and its four-step autoregressive version, \methodar, performs on par.}
\label{tab:replica4}
\vspace{-6pt}
\setlength{\tabcolsep}{4.5pt}
\resizebox{\textwidth}{!}{%
\begin{tabular}{l cccc cccr cccr}
\toprule
& \multicolumn{4}{c}{Replica} & \multicolumn{4}{c}{Sekai2} & \multicolumn{4}{c}{ScanNet++} \\
\cmidrule(lr){2-5} \cmidrule(lr){6-9} \cmidrule(lr){10-13}
Method & PSNR$\uparrow$ & SSIM$\uparrow$ & LPIPS$\downarrow$ & FVD$\downarrow$ & PSNR$\uparrow$ & SSIM$\uparrow$ & LPIPS$\downarrow$ & FVD$\downarrow$ & PSNR$\uparrow$ & SSIM$\uparrow$ & LPIPS$\downarrow$ & FID$\downarrow$ \\
\midrule
FixAnything~\cite{vuong2026fixanything} & 17.98 & 0.729 & 0.403 & 51.4 & 17.54 & 0.588 & 0.427 & 171.5 & 13.66 & 0.560 & 0.580 & 124.0 \\
SEVA~\cite{ZhouGVVYBTRJ2025} & 18.81 & 0.740 & 0.356 & 41.5 & 17.25 & 0.585 & 0.417 & 167.5 & 16.38 & 0.690 & 0.390 & 64.2 \\
AnyRecon~\cite{ChenJYYCLYXGX2026} & 20.77 & 0.773 & 0.324 & 48.0 & 19.93 & 0.648 & \second 0.328 & 127.9 & 17.29 & 0.698 & 0.376 & 63.1 \\
ArtiFixer-1.3B~\cite{LutioFCZWRSTGT2026} & 19.89 & 0.779 & 0.332 & 45.8 & 19.92 & 0.676 & 0.353 & 126.9 & 17.62 & 0.733 & 0.399 & 79.1 \\
ArtiFixer-14B~\cite{LutioFCZWRSTGT2026} & 20.56 & 0.795 & 0.322 & 37.8 & 20.45 & 0.689 & 0.331 & 119.3 & 17.46 & \second 0.736 & 0.395 & 75.3 \\
\midrule
\textbf{\method} & \second 21.87 & \second 0.798 & \second 0.272 & \second 19.2 & \second 20.92 & \second 0.692 & \first 0.296 & \first 74.1 & \first 19.19 & 0.734 & \second 0.340 & \first 57.2 \\
\textbf{\methodar} & \first 21.98 & \first 0.807 & \first 0.270 & \first 19.1 & \first 21.15 & \first 0.694 & \first 0.296 & \second 76.1 & \second 19.01 & \first 0.741 & \first 0.336 & \second 60.2 \\
\bottomrule
\end{tabular}
}
\vspace{-8pt}
\end{table*}

\begin{figure*}[t]
    \centering
    \includegraphics[width=\textwidth]{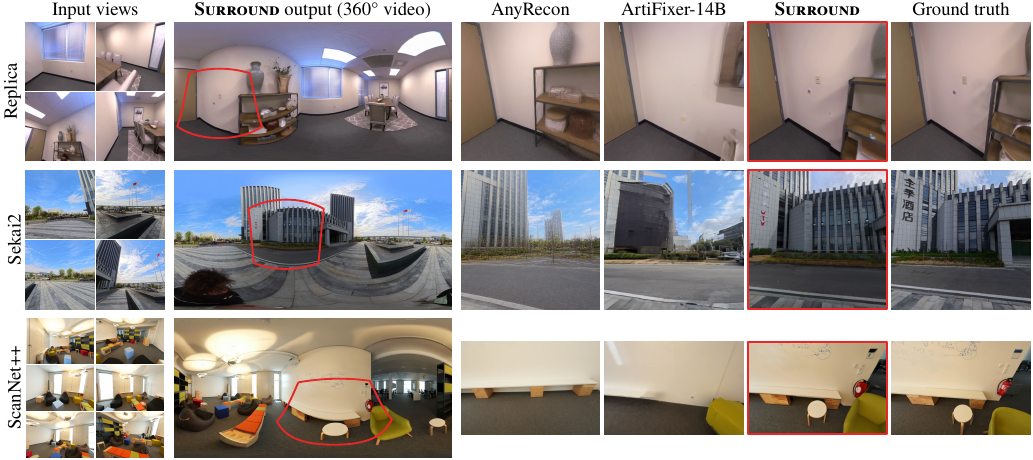}
    \vspace{-0.22in}
    \caption{\textbf{Qualitative comparison on perspective NVS.}
    Given perspective input views, each method generates a video along the same camera path.
    Perspective methods generate only a narrow field of view, so they often hallucinate objects or lose the scene layout under large viewpoint changes.
    \method generates the whole 360° field of view, so its views stay consistent with the input views.
    }
    \label{fig:qualitative}
    \vspace{-0.1in}
\end{figure*}

\section{Experiments}
\label{sec:experiments}

We evaluate \method in two settings.
First, we compare with perspective methods on NVS from sparse perspective images (\cref{sec:exp-sparse}).
Second, we compare with camera-controlled 360° video generation methods, which require a panorama as input (\cref{sec:exp-single}).
On more challenging, hand-designed camera paths, we also compare the camera controllability of \method and these models (\cref{sec:exp-camera}).
In addition, we show that the generated 360° videos give better 3D reconstructions than perspective videos (\cref{sec:exp-3dgs}).
We then conduct ablation studies to assess the contribution of each component (\cref{sec:exp-ablation}), and report the inference speed (\cref{sec:exp-speed}).

\parsection{Implementation details.}
We fine-tune \method from Cosmos 3 Nano \cite{nvidia2026cosmos3} at 1920$\times$960 resolution (81 frames).
We evaluate both the bidirectional model and its autoregressive version (\cref{sec:ar}), which we denote by \methodar.
At test time, we obtain the text prompt by captioning the input views with Gemma 4 \cite{gemma4_2026}.
We provide additional training details in the supplementary material.

\parsection{Datasets.}
We evaluate on synthetic and real scenes from datasets that are disjoint from our training data.
For synthetic scenes, we render 360° videos of 11 Replica scenes \cite{straub2019replica}.
For real scenes, we use 360° videos of 10 Sekai2 scenes \cite{he2026sekai2} and recover their camera poses with rig-based COLMAP.
These 360° videos allow us to resample perspective views in any viewing direction, so we can test more challenging scenarios than those of typical NVS benchmarks.
We also evaluate on ScanNet++ \cite{yeshwanth2023scannetpp} (four scenes, following Zhong et al. \cite{zhong2025taming}), which provides real perspective images.

\subsection{NVS from Sparse Perspective Images}
\label{sec:exp-sparse}

\begin{figure*}[t]
    \centering
    \includegraphics[width=\textwidth]{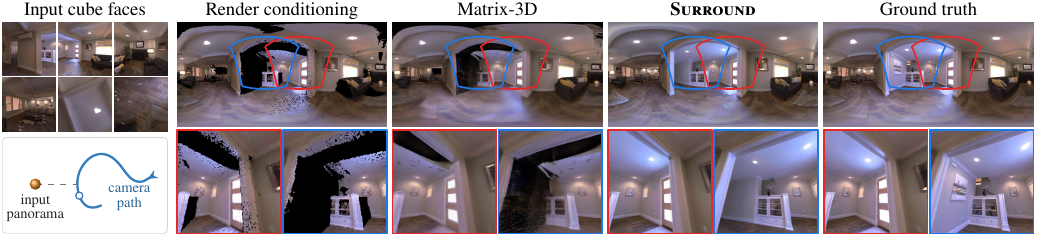}
    \vspace{-0.25in}
    \caption{\textbf{\method still makes full use of an input panorama that lies off the camera path.}
    Here, the camera path does not pass through the input panorama (bottom left).
    Matrix-3D starts from an incomplete render and carries its holes and errors into the video.
    \method also sees the cube faces of the panorama as input views, so it recovers the scene where the renders are wrong or missing.
    }
    \label{fig:singlepano}
    \vspace{-0.1in}
\end{figure*}

\parsection{Setup.}
For Replica and Sekai2, we randomly crop four perspective input views from each test video, such that they share covisible regions.
The target camera paths follow the positions of the test video, with randomly sampled heading directions.
On ScanNet++, we use six input views per scene, and we evaluate every method on held-out test images.

\parsection{Baselines and metrics.}
We compare with four state-of-the-art perspective NVS methods.
FixAnything \cite{vuong2026fixanything} and AnyRecon \cite{ChenJYYCLYXGX2026} condition on perspective renders of the same point cloud as \method, whereas ArtiFixer \cite{LutioFCZWRSTGT2026} conditions on 3DGS renders.
SEVA \cite{ZhouGVVYBTRJ2025} conditions only on the input views and their camera poses encoded as Pl\"ucker rays.
As in standard NVS benchmarks, we report PSNR, SSIM \cite{wang2004ssim}, and LPIPS \cite{zhang2018lpips}, along with FVD \cite{unterthiner2018fvd}.
On ScanNet++, where the test images do not form videos, we report FID \cite{heusel2017fid} instead.
We evaluate on 640$\times$640 perspective crops for Replica and Sekai2, and on 864$\times$576 crops for ScanNet++.

\parsection{Results and discussion.}
Even though we evaluate on perspective views, \method outperforms the perspective methods on all datasets (\cref{tab:replica4}).
This supports our hypothesis that generating 360° video helps, as the model can reason about and generate the full surroundings of the camera at once.
As a result, the views generated by \method stay consistent with the input views, even under large viewpoint changes.
Perspective methods, in contrast, often invent objects or lose the layout of the scene in such cases (\cref{fig:qualitative}).
With only four denoising steps, the distilled \methodar performs on par with the bidirectional model and is 27$\times$ faster (\cref{sec:exp-speed}).
\method is also agnostic to the choice of backbone, as it performs similarly with a different video diffusion model (see the supplementary material).

\subsection{360° Video from a Single Panorama}
\label{sec:exp-single}

\begin{table}[t]
\centering
\caption{\textbf{\method remains accurate even when the camera path does not pass through the input panorama.}
Existing 360° methods require the path to start at the input panorama (\emph{on-path}).
When it does not (\emph{off-path}), OmniRoam and PanoWorld cannot be applied, and Matrix-3D starts from an incomplete render.
\method still uses the full panorama (cube faces) as its input views.}
\label{tab:singlepano}
\vspace{-6pt}
\setlength{\tabcolsep}{3pt}
\resizebox{\linewidth}{!}{%
\begin{tabular}{l ccc ccc}
\toprule
& \multicolumn{3}{c}{On-path} & \multicolumn{3}{c}{Off-path} \\
\cmidrule(lr){2-4} \cmidrule(lr){5-7}
Method & PSNR$\uparrow$ & SSIM$\uparrow$ & LPIPS$\downarrow$ & PSNR$\uparrow$ & SSIM$\uparrow$ & LPIPS$\downarrow$ \\
\midrule
OmniRoam~\cite{LiuLLYWSHTZXSH2026} & 16.11 & 0.655 & 0.423 & -- & -- & -- \\
PanoWorld~\cite{LiZZZFLJDYQ2026} & 14.52 & 0.565 & 0.508 & -- & -- & -- \\
Matrix-3D~\cite{yang2025matrix3d} & 21.01 & \second 0.789 & 0.268 & 17.67 & 0.711 & 0.386 \\
\midrule
\textbf{\method} & \first 22.27 & \first 0.805 & \first 0.214 & \first 20.34 & \second 0.766 & \first 0.251 \\
\textbf{\methodar} & \second 22.14 & \first 0.805 & \second 0.221 & \second 20.28 & \first 0.773 & \second 0.256 \\
\bottomrule
\end{tabular}
}
\vspace{-8pt}
\end{table}

We next compare \method with existing methods for camera-controlled 360° video generation.
These methods are mostly designed to take the input panorama as the first frame, so the camera path must start at the input panorama.
To apply \method in this setting, we project the panorama onto its six cube faces and use them as input views.

\parsection{Baselines.}
We compare with Matrix-3D \cite{yang2025matrix3d}, OmniRoam \cite{LiuLLYWSHTZXSH2026}, and PanoWorld \cite{LiZZZFLJDYQ2026}.
Like \method, Matrix-3D follows the camera path through mesh or point-cloud renders.
OmniRoam and PanoWorld instead encode the camera path with learned embeddings (e.g., of Pl\"ucker rays).

\parsection{Setup.}
We evaluate the full generated 360° videos on Replica in two settings.
In the \emph{on-path} setting, the camera path starts at the input panorama, which serves as its first frame.
In the \emph{off-path} setting, the path does not pass through the input panorama.
This is the general case, where the user chooses the camera path independently of where the input was captured.
Here, OmniRoam and PanoWorld cannot be applied, and Matrix-3D has to start from an incomplete 360° render instead of the input panorama.

\parsection{Results.}
On-path, the models conditioned on renders are far more accurate than the models with learned camera embeddings (\cref{tab:singlepano}).
Off-path, the accuracy of Matrix-3D drops sharply because of its incomplete first frame.
\method, in contrast, performs substantially better, as it still sees the whole panorama through its input cube faces (\cref{fig:singlepano}).

\subsection{Camera Controllability}
\label{sec:exp-camera}

\begin{table}[t]
\centering
\caption{\textbf{Models conditioned on point-cloud renders follow the camera path accurately.}
OmniRoam and PanoWorld encode the camera path with learned embeddings, which generalize poorly to our more challenging paths.
Matrix-3D and \method instead rely on 3D renders and follow these paths much more accurately.
\method achieves this together with the highest image quality.}
\label{tab:camera}
\vspace{-6pt}
\setlength{\tabcolsep}{3pt}
\resizebox{\linewidth}{!}{%
\begin{tabular}{l c c c c c}
\toprule
Method & Camera input & RotErr$\downarrow$ & ATE (\%)$\downarrow$ & Imaging$\uparrow$ & Aesthetic$\uparrow$ \\
\midrule
OmniRoam~\cite{LiuLLYWSHTZXSH2026} & embedding & 15.18° & 4.26 & 0.415 & 0.566 \\
PanoWorld~\cite{LiZZZFLJDYQ2026} & embedding & \phantom{0}9.41° & 7.39 & \second 0.465 & \second 0.583 \\
Matrix-3D~\cite{yang2025matrix3d} & render & \second \phantom{0}0.95° & \second 0.47 & 0.397 & 0.550 \\
\midrule
\textbf{\method} & render & \first \phantom{0}0.88° & \first 0.35 & \first 0.532 & \first 0.608 \\
\bottomrule
\end{tabular}
}
\vspace{-8pt}
\end{table}

Existing 360° video generation methods are typically evaluated on a few simple camera paths \cite{LiuLLYWSHTZXSH2026}.
To test camera controllability beyond these settings, we design more complex camera paths, including changes in altitude, and evaluate how closely each model follows them (details in the supplementary material).
Since measuring camera controllability does not require ground-truth (GT) videos, we start each video from a single panorama \cite{LiuLLYWSHTZXSH2026}.

\parsection{Metrics.}
We recover camera poses from the generated videos with rig-based COLMAP (as in \cref{sec:data}) and align them to the input path with a similarity transformation \cite{umeyama1991least}.
We report the mean rotation error (RotErr) and the absolute trajectory error (ATE, as a percentage of the path length).
For visual quality, we report the VBench imaging and aesthetic quality scores \cite{HuangHYZSJZWJCWCWLQL2024} on perspective crops of the 360° videos.

\parsection{Results.}
Consistent with prior findings for perspective video \cite{vuong2026fixanything, YuXYHLHGWST2026, cao2025uni3c}, methods with learned camera embeddings, such as Pl\"ucker rays, do not generalize well to our challenging camera paths (\cref{tab:camera}).
Matrix-3D and \method, which are conditioned on renders, follow these paths much more accurately.
\method achieves both the most precise camera control and the highest image quality.

\subsection{3DGS from Generated Videos}
\label{sec:exp-3dgs}

\begin{table}[t]
\centering
\caption{\textbf{The 360° videos of \method give the highest-quality 3D reconstructions.}
3DGUT reconstructs each ScanNet++ scene from the input views alone, while \mbox{ArtiFixer-3D} and \methodthreed distill the generated novel views into the initial 3DGUT reconstruction.
Compared with ArtiFixer, the 360° videos of \method cover more of the scene and are globally consistent, leading to better 3D reconstructions.}
\label{tab:recon3d}
\vspace{-6pt}
\setlength{\tabcolsep}{6pt}
\resizebox{0.9\linewidth}{!}{%
\begin{tabular}{l cccr}
\toprule
Method & PSNR$\uparrow$ & SSIM$\uparrow$ & LPIPS$\downarrow$ & FID$\downarrow$ \\
\midrule
3DGUT~\cite{wu2025_3dgut} & 16.67 & 0.648 & 0.498 & 218.5 \\
\mbox{ArtiFixer-3D}~\cite{LutioFCZWRSTGT2026} & \second 19.38 & \second 0.742 & \second 0.424 & \second 132.4 \\
\textbf{\methodthreed} & \first 20.47 & \first 0.759 & \first 0.362 & \first 98.6 \\
\bottomrule
\end{tabular}
}

\vspace{6pt}
\includegraphics[width=\linewidth]{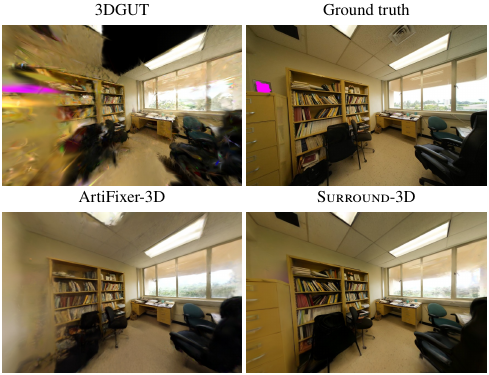}
\vspace{-8pt}
\end{table}

We also evaluate how well the generated videos can be reconstructed into 3DGS scenes.
Such an explicit 3D representation exposes the geometry of the scene and can be rendered efficiently, even on edge devices.

\parsection{Setup.}
For each ScanNet++ scene, both \method and ArtiFixer-14B generate a video along a path through the scene.
Following ArtiFixer \cite{LutioFCZWRSTGT2026}, we then reconstruct each scene from the input views and the generated video using 3DGUT \cite{wu2025_3dgut}.
For \method, we first resample each 360° frame into overlapping perspective views \cite{ReyArYR2022}.
We denote these reconstructions by \mbox{ArtiFixer-3D} and \methodthreed.

\parsection{Results.}
Both \mbox{ArtiFixer-3D} and \methodthreed improve over 3DGUT, since the generated frames fill in the regions far from the input views (\cref{tab:recon3d}).
\methodthreed achieves the highest quality, improving PSNR by about 1\,dB and LPIPS by about 15\% over \mbox{ArtiFixer-3D}.
ArtiFixer generates perspective views with a limited field of view.
The 360° videos of \method, in contrast, cover the whole scene and stay globally consistent, yielding better 3D reconstructions.

\begin{figure*}[t]
    \centering
    \includegraphics[width=\textwidth]{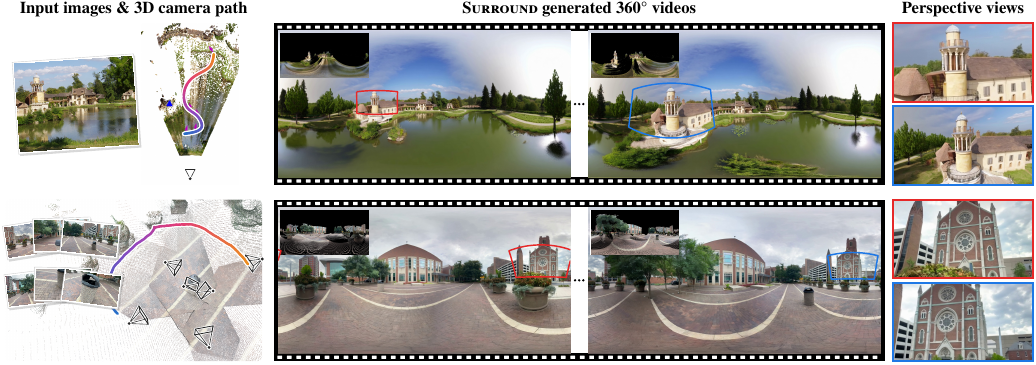}
    \vspace{-0.26in}
    \caption{\textbf{\method generates high-resolution (2880$\times$1440) 360° videos from one or more input images.}
    We show the input images and the camera path (left), the generated videos with their renders (middle), and perspective crops that stay consistent across frames (right).
    }
    \label{fig:showcase}
\end{figure*}

\subsection{Ablation Studies}
\label{sec:exp-ablation}

\begin{table}[t]
\centering
\caption{\textbf{With the same backbone and training data, generating 360° video outperforms generating perspective video.}
Both models have the same architecture and differ only in their output.
The perspective model generates the test views directly, whereas those of \method are cropped from its 360° output.
}
\label{tab:abl_output}
\vspace{-6pt}
\setlength{\tabcolsep}{2.5pt}
\resizebox{\linewidth}{!}{%
\begin{tabular}{l ccc ccc}
\toprule
& \multicolumn{3}{c}{Replica} & \multicolumn{3}{c}{Sekai2} \\
\cmidrule(lr){2-4} \cmidrule(lr){5-7}
Variant & PSNR$\uparrow$ & SSIM$\uparrow$ & LPIPS$\downarrow$ & PSNR$\uparrow$ & SSIM$\uparrow$ & LPIPS$\downarrow$ \\
\midrule
Perspective version & 21.05 & 0.775 & 0.308 & 19.66 & 0.630 & 0.342 \\
\method (360°) & \first 21.87 & \first 0.798 & \first 0.272 & \first 20.92 & \first 0.692 & \first 0.296 \\
\bottomrule
\end{tabular}
}
\vspace{-8pt}
\end{table}

\begin{table}[t]
\centering
\caption{\textbf{The input views provide essential appearance information to the model.}
Without them, the model sees only the renders, which contain missing regions and reconstruction errors.
Combining both sources of information achieves substantially better results.}
\label{tab:abl_views}
\vspace{-6pt}
\setlength{\tabcolsep}{2.5pt}
\resizebox{\linewidth}{!}{%
\begin{tabular}{l ccc ccc}
\toprule
& \multicolumn{3}{c}{Replica} & \multicolumn{3}{c}{Sekai2} \\
\cmidrule(lr){2-4} \cmidrule(lr){5-7}
Variant & PSNR$\uparrow$ & SSIM$\uparrow$ & LPIPS$\downarrow$ & PSNR$\uparrow$ & SSIM$\uparrow$ & LPIPS$\downarrow$ \\
\midrule
w/o view prefix & 19.58 & 0.758 & 0.341 & 16.82 & 0.607 & 0.395 \\
\method & \first 21.87 & \first 0.798 & \first 0.272 & \first 20.92 & \first 0.692 & \first 0.296 \\
\bottomrule
\end{tabular}
}
\vspace{-8pt}
\end{table}

We first test our hypothesis that 360° video is a better output than perspective video by comparing \method with a perspective version of itself.
We then study the benefit of conditioning on the input perspective views in addition to the point-cloud renders.
We also evaluate how the quality and density of the point cloud affect the generation quality.

\parsection{360° output outperforms perspective output.}
To isolate the effect of the output representation, we train a perspective version of \method with the same backbone and training data.
Instead of conditioning on panoramic renders and generating 360° video, it conditions on perspective renders and generates perspective video.
\method outperforms its perspective version on both datasets (\cref{tab:abl_output}), indicating that the gains come from generating 360° video.

\parsection{Input perspective views are crucial for appearance.}
To measure how much \method relies on the input views, we train a model without the view prefix.
This model sees the scene only through the point-cloud renders.
Without the input views, PSNR drops by 2.3\,dB on Replica and 4.1\,dB on Sekai2 (\cref{tab:abl_views}), as the renders convey the geometry but not the appearance of the scene.
\begin{table}[t]
\centering
\caption{\textbf{More accurate 3D reconstruction benefits \method.}
VGGT-$\Omega$ improves over MapAnything, and a point cloud from GT depth (upper bound) substantially improves all metrics.
}
\label{tab:abl_quality}
\vspace{-6pt}
\setlength{\tabcolsep}{2.5pt}
\resizebox{\linewidth}{!}{%
\begin{tabular}{l ccc ccc}
\toprule
& \multicolumn{3}{c}{Replica} & \multicolumn{3}{c}{ScanNet++} \\
\cmidrule(lr){2-4} \cmidrule(lr){5-7}
Point cloud & PSNR$\uparrow$ & SSIM$\uparrow$ & LPIPS$\downarrow$ & PSNR$\uparrow$ & SSIM$\uparrow$ & LPIPS$\downarrow$ \\
\midrule
MapAnything~\cite{keetha2026mapanything} & 21.87 & 0.798 & 0.272 & 19.19 & 0.734 & 0.340 \\
VGGT-$\Omega$~\cite{WangCZKSLBNVR2026} & \second 22.12 & \second 0.805 & \second 0.268 & \second 19.74 & \second 0.745 & \second 0.328 \\
\midrule
GT depth & \first 23.46 & \first 0.823 & \first 0.245 & \first 20.98 & \first 0.766 & \first 0.304 \\
\bottomrule
\end{tabular}
}
\vspace{-8pt}
\end{table}

\parsection{\method improves with point-cloud quality.}
Since \method follows the geometry of the renders, a more accurate point cloud should improve its output.
We therefore replace the MapAnything point cloud with point clouds from VGGT-$\Omega$ \cite{WangCZKSLBNVR2026} and from GT depth, the latter serving as an upper bound.
With GT depth, PSNR improves substantially on Replica and ScanNet++ (\cref{tab:abl_quality}), showing that \method can directly benefit from future progress in 3D reconstruction.

\parsection{A sparse point cloud suffices.}
Finally, we randomly subsample the MapAnything point cloud before rendering.
Accuracy remains similar at 20\% of the points and drops only moderately at 10\% (\cref{tab:abl_density}).
With only 1\% or 2\%, the renders cover too little of the panorama, and the videos no longer follow the camera path.
A sparse point cloud thus suffices, as long as its renders still convey the camera motion and let the model associate them with the input views.

\subsection{Inference Speed}
\label{sec:exp-speed}

On a single B200 GPU, \method generates 1920$\times$960 video at 0.25 FPS with 40 denoising steps.
Autoregressive distillation with four denoising steps and a fixed-size cache speeds up \method by about 27$\times$.
At 6.8 FPS, \methodar enables efficient streaming of 360° video.

\subsection{Additional Qualitative Results}
\label{sec:exp-more}

To show that \method can scale to higher resolutions, we further fine-tune it at 2880$\times$1440.
In the resulting 360° videos (\cref{fig:showcase}), perspective crops stay consistent across frames.
Please see the supplementary material for additional high-resolution results.

\begin{table}[t]
\centering
\caption{\textbf{\method remains accurate with a much sparser point cloud.}
We randomly subsample the point cloud before rendering. Accuracy remains similar with 20\% of the points and drops only moderately with 10\%.}
\label{tab:abl_density}
\vspace{-6pt}
\setlength{\tabcolsep}{2.5pt}
\resizebox{\linewidth}{!}{%
\begin{tabular}{c ccc ccc}
\toprule
& \multicolumn{3}{c}{Replica} & \multicolumn{3}{c}{Sekai2} \\
\cmidrule(lr){2-4} \cmidrule(lr){5-7}
Point density & PSNR$\uparrow$ & SSIM$\uparrow$ & LPIPS$\downarrow$ & PSNR$\uparrow$ & SSIM$\uparrow$ & LPIPS$\downarrow$ \\
\midrule
1\% & 12.85 & 0.635 & 0.540 & 15.43 & 0.545 & 0.466 \\
2\% & 13.93 & 0.659 & 0.499 & 17.64 & 0.596 & 0.393 \\
5\% & 18.34 & 0.744 & 0.363 & 19.68 & 0.650 & 0.329 \\
10\% & 20.52 & 0.779 & 0.301 & 20.41 & 0.675 & 0.310 \\
20\% & 21.38 & 0.791 & 0.281 & 20.80 & \second 0.687 & 0.301 \\
50\% & \second 21.80 & \second 0.797 & \second 0.273 & \second 20.89 & \first 0.692 & \second 0.297 \\
100\% & \first 21.87 & \first 0.798 & \first 0.272 & \first 20.92 & \first 0.692 & \first 0.296 \\
\bottomrule
\end{tabular}
}
\vspace{-4pt}
\end{table}

\section{Conclusion}
\label{sec:conclusion}

We presented \method, which generates camera-controllable 360° video from unordered perspective images, using panoramic point-cloud renders for camera control and the input images as context for appearance.
Our experiments support our central hypothesis that 360° video is a better output than perspective video for novel-view synthesis from sparse images.
\method outperforms both perspective NVS methods and existing 360° video generation methods, with more consistent views and more accurate camera control.
Its few-step autoregressive version streams 360° video at up to 6.8 FPS with only a small, fixed-size cache.
When an explicit 3D representation is needed, the generated videos can be reconstructed into high-quality 3DGS scenes.

\parsection{Limitations.}
\method relies on the reconstructed 3D geometry, so reconstruction errors can propagate to the generated video.
Generating 360° video is also much more expensive than generating perspective video, especially at high resolution.
Finally, although 360° frames serve as a strong form of memory, our fixed-size cache may not preserve regions that stay occluded for a long time.
Feeding the generated videos back into the 3D representation could address this limitation and yield a more complete 3D scene.

\section*{LLM Usage Statement}
\label{sec:llm-usage}

We used GPT (OpenAI), Claude (Anthropic), and Muse (Meta) as collaborative assistants, primarily for code development, debugging, and manuscript writing, including improvements to clarity, grammar, and presentation.
The authors conceived all research ideas, made all methodological decisions, and directed and verified all experiments, analyses, and conclusions.
All AI-assisted outputs were reviewed and validated by the authors.

\section*{Acknowledgements}

We are grateful to Ethan Weber and Duncan Zauss for the foundation and infrastructure this work is built on.
We also thank Jonathon Luiten, Jensen (Jinghao) Zhou, Michael Zollh\"ofer, Binbin Huang, Wonjoon Jin and Balamurugan Thambiraja for helpful discussions and support at different stages of the project.

{
    \small
    \bibliographystyle{ieeenat_fullname}
    \bibliography{main,Surround-CR}

@String{AAAI           = {AAAI}}

@String{CVPR           = {CVPR}}

@String{dec            = {December}}

@String{ECCV           = {ECCV}}

@String{feb            = {February}}

@String{ICCV           = {ICCV}}

@String{ICLR           = {ICLR}}

@String{jan            = {January}}

@String{jul            = {July}}

@String{jun            = {June}}

@String{may            = {May}}

@String{NeurIPS        = {NeurIPS}}

@String{NIPS           = {NIPS}}

@String{PAMI           = {IEEE Trans. Pattern Anal. Mach. Intell.}}

@String{Proc3DV        = {3DV}}

@String{ProcSIGASIA    = {ACM Trans. Graph.}}

@String{ProcSIGGRAPH   = {ACM Trans. Graph.}}

@String{SIGAsiaConf    = {SIGGRAPH Asia}}

@String{SIGGRAPH       = {SIGGRAPH}}

@String{SIGGRAPHConf   = {SIGGRAPH}}

@String{TIP            = {IEEE Transactions on Image Processing}}

@String{TOG            = {ACM Trans. Graph.}}

@String{TVCG           = {IEEE Trans. Vis. Comput. Graph.}}

@String{VR             = {IEEE VR}}

@Article{BerteYLR2020,
  author    = {Tobias Bertel and Mingze Yuan and Reuben Lindroos and Christian Richardt},
  journal   = ProcSIGASIA,
  title     = {{OmniPhotos}: Casual 360° {VR} Photography},
  year      = {2020},
  _issn      = {0730-0301},
  _month     = dec,
  number    = {6},
  pages     = {266:1--12},
  volume    = {39},
  abstract  = {Virtual reality headsets are becoming increasingly popular, yet it remains difficult for casual users to capture immersive 360° VR panoramas. State-of-the-art approaches require capture times of usually far more than a minute and are often limited in their supported range of head motion. We introduce OmniPhotos, a novel approach for quickly and casually capturing high-quality 360° panoramas with motion parallax. Our approach requires a single sweep with a consumer 360° video camera as input, which takes less than 3 seconds to capture with a rotating selfie stick or 10 seconds handheld. This is the fastest capture time for any VR photography approach supporting motion parallax by an order of magnitude. We improve the visual rendering quality of our OmniPhotos by alleviating vertical distortion using a novel deformable proxy geometry, which we fit to a sparse 3D reconstruction of captured scenes. In addition, the 360° input views significantly expand the available viewing area, and thus the range of motion, compared to previous approaches. We have captured more than 50 OmniPhotos and show video results for a large variety of scenes. We will make our code available.},
  doi       = {10.1145/3414685.3417770},
  _url       = {https://richardt.name/omniphotos/},
}

@InProceedings{ChenCTLWLZPHGLWR2026,
  author    = {Ting-Hsuan Chen and Ying-Huan Chen and Tao Tu and Jie-Ying Lee and Cho-Ying Wu and Fangzhou Lin and Hengyuan Zhang and David Paz and Xinyu Huang and Yuliang Guo and Yu-Lun Liu and Yue Wang and Liu Ren},
  title     = {Pantheon360: Taming Digital Twin Generation via {3D}-Aware 360° Video Diffusion},
  booktitle = CVPR,
  year      = {2026},
  abstract  = {Generating complete digital twins from videos requires precise camera control, global scene coverage, and strict spatial-temporal consistency constraints that remain challenging for perspective video generators due to their limited field of view (FoV). Their narrow FoV forces long or multi-view trajectories, amplifying cross-view inconsistency and temporal drift. We argue that 360° video generation offers a natural solution: panoramic coverage simplifies trajectory design and provides a strong global context for maintaining coherence. We introduce Pantheon360: Taming Digital Twin Generation via 3D-Aware 360° Video Diffusion, a controllable 360° video generation framework that synthesizes high-fidelity videos from sparse 360° inputs. The key idea is an explicit 3D Cache, reconstructed from the input, which serves as a geometric scaffold for any user-defined camera path. This allows the diffusion model to focus on photorealistic texture refinement while the 3D Cache enforces global geometric consistency. Experiments show that Pantheon360 achieves superior visual quality and unmatched geometric coherence, enabling reliable and flexible 360° scene generation for downstream simulation and digital-twin applications.},
  arxiv     = {2605.25449},
  _url       = {https://koi953215.github.io/pantheon360_page/},
}

@InProceedings{ChenJYYCLYXGX2026,
  author    = {Yutian Chen and Renbiao Jin and Tianshuo Yang and Mingxin Yang and Xin Cai and Yawen Luo and Mulin Yu and Linning Xu and Shi Guo and Tianfan Xue},
  booktitle = SIGAsiaConf,
  title     = {{AnyRecon}: Arbitrary-View {3D} Reconstruction with Video Diffusion Model},
  year      = {2026},
  pages     = {131:1--11},
  abstract  = {Sparse-view 3D reconstruction is essential for modeling scenes from casual captures, but remain challenging for non-generative reconstruction. Existing diffusion-based approaches mitigates this issues by synthesizing novel views, but they often condition on only one or two capture frames, which restricts geometric consistency and limits scalability to large or diverse scenes. We propose AnyRecon, a scalable framework for reconstruction from arbitrary and unordered sparse inputs that preserves explicit geometric control while supporting flexible conditioning cardinality. To support long-range conditioning, our method constructs a persistent global scene memory via a prepended capture view cache, and removes temporal compression to maintain frame-level correspondence under large viewpoint changes. Beyond better generative model, we also find that the interplay between generation and reconstruction is crucial for large-scale 3D scenes. Thus, we introduce a geometry-aware conditioning strategy that couples generation and reconstruction through an explicit 3D geometric memory and geometry-driven capture-view retrieval. To ensure efficiency, we combine 4-step diffusion distillation with context-window sparse attention to reduce quadratic complexity. Extensive experiments demonstrate robust and scalable reconstruction across irregular inputs, large viewpoint gaps, and long trajectories.},
  arxiv     = {2604.19747},
  doi       = {10.1145/3829340.3842327},
  _url       = {https://yutian10.github.io/AnyRecon/},
}

@Unpublished{ChoiCKJCSK2026,
  author    = {Hyunwook Choi and Dahyun Chung and Hyunsung Kim and Siyoon Jin and Jinhyeok Choi and Junyoung Seo and Seungryong Kim},
  note      = {\href{https://arxiv.org/abs/2610.02162}{arXiv:2610.02162}},
  title     = {{World Observer}: Joint Actor-Observer Generation for Persistent World Modeling},
  year      = {2026},
  abstract  = {How can a world model continuously observe regions beyond the actor's current view? Video world models simulate how an environment evolves from an agent's actions, yet remain actor-centric. Once an object leaves the actor's view, they lose direct evidence of its evolution, often failing to preserve its state and dynamics upon re-entry. To address this, we introduce World Observer, which decouples observing from acting by jointly generating a perspective actor for the agent-centric view with one or more panoramic observers that watch selected world regions. This allows objects that leave the actor's view to remain visually evolving in an observer, so their updated states are reflected when they re-enter. We ground the actor and observers by warping from a shared panoramic source for explicit geometric correspondence, and introduce an Observer Sink of high-resolution perspective references to restore fine appearance upon re-entry. Since the observers are decoupled from the actor, they can be placed freely across the scene, extended to multiple locations for broader coverage, and driven by control signals to steer out-of-view evolution. To evaluate out-of-view evolution, we further introduce world-space metrics and a benchmark spanning real and synthetic scenes. World Observer substantially improves out-of-view dynamics while remaining competitive in visual fidelity, camera control, and 3D adherence.},
  arxiv     = {2610.02162},
  _url       = {https://cvlab-kaist.github.io/world-observer/},
}

@InProceedings{FangZLLZCZ2025,
  author    = {Zixun Fang and Kai Zhu and Zhiheng Liu and Yu Liu and Wei Zhai and Yang Cao and Zheng-Jun Zha},
  title     = {{ViewPoint}: Panoramic Video Generation with Pretrained Diffusion Models},
  booktitle = NeurIPS,
  year      = {2025},
  abstract  = {Panoramic video generation aims to synthesize 360-degree immersive videos, holding significant importance in the fields of VR, world models, and spatial intelligence. Existing works fail to synthesize high-quality panoramic videos due to the inherent modality gap between panoramic data and perspective data, which constitutes the majority of the training data for modern diffusion models. In this paper, we propose a novel framework utilizing pretrained perspective video models for generating panoramic videos. Specifically, we design a novel panorama representation named ViewPoint map, which possesses global spatial continuity and fine-grained visual details simultaneously. With our proposed Pano-Perspective attention mechanism, the model benefits from pretrained perspective priors and captures the panoramic spatial correlations of the ViewPoint map effectively. Extensive experiments demonstrate that our method can synthesize highly dynamic and spatially consistent panoramic videos, achieving state-of-the-art performance and surpassing previous methods.},
  arxiv     = {2506.23513},
  _url       = {https://becauseimbatman0.github.io/ViewPoint},
}

@InProceedings{HeXGWDLY2025,
  author    = {Hao He and Yinghao Xu and Yuwei Guo and Gordon Wetzstein and Bo Dai and Hongsheng Li and Ceyuan Yang},
  booktitle = ICLR,
  title     = {{CameraCtrl}: Enabling Camera Control for Video Diffusion Models},
  year      = {2025},
  abstract  = {Controllability plays a crucial role in video generation since it allows users to create desired content. However, existing models largely overlooked the precise control of camera pose that serves as a cinematic language to express deeper narrative nuances. To alleviate this issue, we introduce CameraCtrl, enabling accurate camera pose control for text-to-video(T2V) models. After precisely parameterizing the camera trajectory, a plug-and-play camera module is then trained on a T2V model, leaving others untouched. Additionally, a comprehensive study on the effect of various datasets is also conducted, suggesting that videos with diverse camera distribution and similar appearances indeed enhance controllability and generalization. Experimental results demonstrate the effectiveness of CameraCtrl in achieving precise and domain-adaptive camera control, marking a step forward in the pursuit of dynamic and customized video storytelling from textual and camera pose inputs. Our project website is at: https://hehao13.github.io/projects-CameraCtrl/.},
  arxiv     = {2404.02101},
  _url       = {https://hehao13.github.io/projects-CameraCtrl/},
}

@InProceedings{HuangHYZSJZWJCWCWLQL2024,
  author    = {Ziqi Huang and Yinan He and Jiashuo Yu and Fan Zhang and Chenyang Si and Yuming Jiang and Yuanhan Zhang and Tianxing Wu and Qingyang Jin and Nattapol Chanpaisit and Yaohui Wang and Xinyuan Chen and Limin Wang and Dahua Lin and Yu Qiao and Ziwei Liu},
  booktitle = CVPR,
  title     = {{VBench}: Comprehensive Benchmark Suite for Video Generative Models},
  year      = {2024},
  abstract  = {Video generation has witnessed significant advancements, yet evaluating these models remains a challenge. A comprehensive evaluation benchmark for video generation is indispensable for two reasons: 1) Existing metrics do not fully align with human perceptions; 2) An ideal evaluation system should provide insights to inform future developments of video generation. To this end, we present VBench, a comprehensive benchmark suite that dissects "video generation quality" into specific, hierarchical, and disentangled dimensions, each with tailored prompts and evaluation methods. VBench has three appealing properties: 1) Comprehensive Dimensions: VBench comprises 16 dimensions in video generation (e.g., subject identity inconsistency, motion smoothness, temporal flickering, and spatial relationship, etc). The evaluation metrics with fine-grained levels reveal individual models' strengths and weaknesses. 2) Human Alignment: We also provide a dataset of human preference annotations to validate our benchmarks' alignment with human perception, for each evaluation dimension respectively. 3) Valuable Insights: We look into current models' ability across various evaluation dimensions, and various content types. We also investigate the gaps between video and image generation models. We will open-source VBench, including all prompts, evaluation methods, generated videos, and human preference annotations, and also include more video generation models in VBench to drive forward the field of video generation.},
  arxiv     = {2311.17982},
  _url       = {https://vchitect.github.io/VBench-project/},
}

@Article{JangMKKRK2022,
  author    = {Hyeonjoong Jang and Andréas Meuleman and Dahyun Kang and Donggun Kim and Christian Richardt and Min H. Kim},
  journal   = ProcSIGGRAPH,
  title     = {Egocentric Scene Reconstruction from an Omnidirectional Video},
  year      = {2022},
  _issn      = {0730-0301},
  _month     = jul,
  number    = {4},
  pages     = {100:1--12},
  volume    = {41},
  abstract  = {Omnidirectional videos capture environmental scenes effectively, but they have rarely been used for geometry reconstruction. In this work, we propose an egocentric 3D reconstruction method that can acquire scene geometry with high accuracy from a short egocentric omnidirectional video. To this end, we first estimate per-frame depth using a spherical disparity network. We then fuse per-frame depth estimates into a novel spherical binoctree data structure that is specifically designed to tolerate spherical depth estimation errors. By subdividing the spherical space into binary tree and octree nodes that represent spherical frustums adaptively, the spherical binoctree effectively enables egocentric surface geometry reconstruction for environmental scenes while simultaneously assigning high-resolution nodes for closely observed surfaces. This allows to reconstruct an entire scene from a short video captured with a small camera trajectory. Experimental results validate the effectiveness and accuracy of our approach for reconstructing the 3D geometry of environmental scenes from short egocentric omnidirectional video inputs. We further demonstrate various applications using a conventional omnidirectional camera, including novel-view synthesis, object insertion, and relighting of scenes using reconstructed 3D models with texture.},
  doi       = {10.1145/3528223.3530074},
  keywords  = {360° video, binoctree, TSDF fusion, 3D reconstruction, spherical disparity},
  _url       = {http://vclab.kaist.ac.kr/siggraph2022p2/},
}

@InProceedings{KalisOMHST2025,
  author    = {Nikolai Kalischek and Michael Oechsle and Fabian Manhardt and Philipp Henzler and Konrad Schindler and Federico Tombari},
  title     = {{CubeDiff}: Repurposing Diffusion-Based Image Models for Panorama Generation},
  booktitle = ICLR,
  year      = {2025},
  abstract  = {We introduce a novel method for generating 360° panoramas from text prompts or images. Our approach leverages recent advances in 3D generation by employing multi-view diffusion models to jointly synthesize the six faces of a cubemap. Unlike previous methods that rely on processing equirectangular projections or autoregressive generation, our method treats each face as a standard perspective image, simplifying the generation process and enabling the use of existing multi-view diffusion models. We demonstrate that these models can be adapted to produce high-quality cubemaps without requiring correspondence-aware attention layers. Our model allows for fine-grained text control, generates high resolution panorama images and generalizes well beyond its training set, whilst achieving state-of-the-art results, both qualitatively and quantitatively. Project page: https://cubediff.github.io/},
  arxiv     = {2501.17162},
  _url       = {https://cubediff.github.io/},
}

@InProceedings{LiPYXZZLKWTF2025,
  author    = {Renjie Li and Panwang Pan and Bangbang Yang and Dejia Xu and Shijie Zhou and Xuanyang Zhang and Zeming Li and Achuta Kadambi and Zhangyang Wang and Zhengzhong Tu and Zhiwen Fan},
  title     = {{4K4DGen}: Panoramic {4D} Generation at {4K} Resolution},
  booktitle = ICLR,
  year      = {2025},
  abstract  = {The blooming of virtual reality and augmented reality (VR/AR) technologies has driven an increasing demand for the creation of high-quality, immersive, and dynamic environments. However, existing generative techniques either focus solely on dynamic objects or perform outpainting from a single perspective image, failing to meet the requirements of VR/AR applications that need free-viewpoint, 360° virtual views where users can move in all directions. In this work, we tackle the challenging task of elevating a single panorama to an immersive 4D experience. For the first time, we demonstrate the capability to generate omnidirectional dynamic scenes with 360° views at 4K (4096 $\times$ 2048) resolution, thereby providing an immersive user experience. Our method introduces a pipeline that facilitates natural scene animations and optimizes a set of dynamic Gaussians using efficient splatting techniques for real-time exploration. To overcome the lack of scene-scale annotated 4D data and models, especially in panoramic formats, we propose a novel \textbfPanoramic Denoiser that adapts generic 2D diffusion priors to animate consistently in 360° images, transforming them into panoramic videos with dynamic scenes at targeted regions. Subsequently, we propose \textbfDynamic Panoramic Lifting to elevate the panoramic video into a 4D immersive environment while preserving spatial and temporal consistency. By transferring prior knowledge from 2D models in the perspective domain to the panoramic domain and the 4D lifting with spatial appearance and geometry regularization, we achieve high-quality Panorama-to-4D generation at a resolution of 4K for the first time.},
  arxiv     = {2406.13527},
  _url       = {https://4k4dgen.github.io/},
}

@InProceedings{LiuLLYWSHTZXSH2026,
  author    = {Yuheng Liu and Xin Lin and Xinke Li and Baihan Yang and Chen Wang and Kalyan Sunkavalli and Yannick Hold-Geoffroy and Hao Tan and Kai Zhang and Xiaohui Xie and Zifan Shi and Yiwei Hu},
  booktitle = SIGGRAPHConf,
  title     = {{OmniRoam}: World Wandering via Long-Horizon Panoramic Video Generation},
  year      = {2026},
  pages     = {34:1--12},
  abstract  = {Modeling scenes using video generation models has garnered growing research interest in recent years. However, most existing approaches rely on perspective video models that synthesize only limited observations of a scene, leading to issues of completeness and global consistency. We propose OmniRoam, a controllable panoramic video generation framework that exploits the rich per-frame scene coverage and inherent long-term spatial and temporal consistency of panoramic representation, enabling long-horizon scene wandering. Our framework begins with a preview stage, where a trajectory-controlled video generation model creates a quick overview of the scene from a given input image or video. Then, in the refine stage, this video is temporally extended and spatially upsampled to produce long-range, high-resolution videos, thus enabling high-fidelity world wandering. To train our model, we introduce two panoramic video datasets that incorporate both synthetic and real-world captured videos. Experiments show that our framework consistently outperforms state-of-the-art methods in terms of visual quality, controllability, and long-term scene consistency, both qualitatively and quantitatively. We further showcase several extensions of this framework, including real-time video generation and 3D reconstruction. Code is available at https://github.com/yuhengliu02/OmniRoam.},
  arxiv     = {2603.30045},
  doi       = {10.1145/3799902.3811180},
  _url       = {https://github.com/yuhengliu02/OmniRoam},
}

@InProceedings{LiWLZDGXS2026,
  author    = {Lingen Li and Guangzhi Wang and Xiaoyu Li and Zhaoyang Zhang and Qi Dou and Jinwei Gu and Tianfan Xue and Ying Shan},
  title     = {{CubeComposer}: Spatio-Temporal Autoregressive {4K} 360° Video Generation from Perspective Video},
  booktitle = CVPR,
  year      = {2026},
  abstract  = {Generating high-quality 360° panoramic videos from perspective input is one of the crucial applications for virtual reality (VR), whereby high-resolution videos are especially important for immersive experience. Existing methods are constrained by computational limitations of vanilla diffusion models, only supporting $\leq$ 1K resolution native generation and relying on suboptimal post super-resolution to increase resolution. We introduce CubeComposer, a novel spatio-temporal autoregressive diffusion model that natively generates 4K-resolution 360° videos. By decomposing videos into cubemap representations with six faces, CubeComposer autoregressively synthesizes content in a well-planned spatio-temporal order, reducing memory demands while enabling high-resolution output. Specifically, to address challenges in multi-dimensional autoregression, we propose: (1) a spatio-temporal autoregressive strategy that orchestrates 360° video generation across cube faces and time windows for coherent synthesis; (2) a cube face context management mechanism, equipped with a sparse context attention design to improve efficiency; and (3) continuity-aware techniques, including cube-aware positional encoding, padding, and blending to eliminate boundary seams. Extensive experiments on benchmark datasets demonstrate that CubeComposer outperforms state-of-the-art methods in native resolution and visual quality, supporting practical VR application scenarios. Project page: https://lg-li.github.io/project/cubecomposer},
  arxiv     = {2603.04291},
  _url       = {https://lg-li.github.io/project/cubecomposer},
}

@Unpublished{LiZZZFLJDYQ2026,
  author    = {Haoyuan Li and Dizhe Zhang and Yuemei Zhou and Xiangkai Zhang and Haoran Feng and Xiaofan Lin and Wenjie Jiang and Bo Du and Ming-Hsuan Yang and Lu Qi},
  note      = {\href{https://arxiv.org/abs/2607.09661}{arXiv:2607.09661}},
  title     = {{PanoWorld}: Real-World Panoramic Generation},
  year      = {2026},
  abstract  = {In this work, we aim to address the challenge of long-range memory in panoramic world models by exploiting the rotation-equivariant property of omnidirectional representations, where rotation can be treated as an implicit geometric http://transformation.Buildingon this insight, we propose PanoWorld, which simplifies camera trajectories into translations via fixed headings for both current-action modeling and long-range memory through Dense Panoramic Ray-Conditioning (DPRC) and Geometry-aware Memory Augmentation (GMA).Then, a three-stage training pipeline is introduced to progressively optimize each component. To better evaluate physical consistency under large-scale spatial variations and diverse illumination conditions, where existing datasets are relatively stable, we construct World360, a large-scale dataset consisting of both real-world video clips collected via panoramic unmanned aerial vehicles and high-quality simulated clips generated by http://AirSim360.Extensiveexperiments on World360 demonstrate the effectiveness of PanoWorld, outperforming alternative methods by a large http://margin.Ourmodels, training code, and dataset will be publicly available. More information can be found on our project page: https://lihaoy-ux.github.io/panoworld-page/.},
  arxiv     = {2607.09661},
  _url       = {https://lihaoy-ux.github.io/panoworld-page/},
}

@InProceedings{LuoWFSM2025,
  author    = {Rundong Luo and Matthew Wallingford and Ali Farhadi and Noah Snavely and Wei-Chiu Ma},
  title     = {Beyond the Frame: Generating 360° Panoramic Videos from Perspective Videos},
  booktitle = ICCV,
  year      = {2025},
  abstract  = {360° videos have emerged as a promising medium to represent our dynamic visual world. Compared to the "tunnel vision" of standard cameras, their borderless field of view offers a more complete perspective of our surroundings. While existing video models excel at producing standard videos, their ability to generate full panoramic videos remains elusive. In this paper, we investigate the task of video-to-360° generation: given a perspective video as input, our goal is to generate a full panoramic video that is consistent with the original video. Unlike conventional video generation tasks, the output's field of view is significantly larger, and the model is required to have a deep understanding of both the spatial layout of the scene and the dynamics of objects to maintain spatio-temporal consistency. To address these challenges, we first leverage the abundant 360° videos available online and develop a high-quality data filtering pipeline to curate pairwise training data. We then carefully design a series of geometry- and motion-aware operations to facilitate the learning process and improve the quality of 360° video generation. Experimental results demonstrate that our model can generate realistic and coherent 360° videos from in-the-wild perspective video. In addition, we showcase its potential applications, including video stabilization, camera viewpoint control, and interactive visual question answering.},
  arxiv     = {2504.07940},
  _url       = {https://red-fairy.github.io/argus/},
}

@InProceedings{LutioFCZWRSTGT2026,
  author    = {Riccardo de Lutio and Tobias Fischer and Yen-Yu Chang and Yuxuan Zhang and Jay Zhangjie Wu and Xuanchi Ren and Tianchang Shen and Katarina Tothova and Zan Gojcic and Haithem Turki},
  title     = {{ArtiFixer}: Enhancing and Extending {3D} Reconstruction with Auto-Regressive Diffusion Models},
  booktitle = SIGGRAPHConf,
  year      = {2026},
  abstract  = {Per-scene optimization methods such as 3D Gaussian Splatting provide state-of-the-art novel view synthesis quality but extrapolate poorly to under-observed areas. Methods that leverage generative priors to correct artifacts in these areas hold promise but currently suffer from two shortcomings. The first is scalability, as existing methods use image diffusion models or bidirectional video models that are limited in the number of views they can generate in a single pass (and thus require a costly iterative distillation process for consistency). The second is quality itself, as generators used in prior work tend to produce outputs that are inconsistent with existing scene content and fail entirely in completely unobserved regions. To solve these, we propose a two-stage pipeline that leverages two key insights. First, we train a powerful bidirectional generative model with a novel opacity mixing strategy that encourages consistency with existing observations while retaining the model's ability to extrapolate novel content in unseen areas. Second, we distill it into a causal auto-regressive model that generates hundreds of frames in a single pass. This model can directly produce novel views or serve as pseudo-supervision to improve the underlying 3D representation in a simple and highly efficient manner. We evaluate our method extensively and demonstrate that it can generate plausible reconstructions in scenarios where existing approaches fail completely. When measured on commonly benchmarked datasets, we outperform existing all existing baselines by a wide margin, exceeding prior state-of-the-art methods by 1-3 dB PSNR.},
  arxiv     = {2603.00492},
  doi       = {10.1145/3799902.3811060},
  _url       = {https://artifixer2026.github.io/},
}

@Article{ReyArR2025,
  author    = {Manuel Rey-Area and Christian Richardt},
  journal   = TVCG,
  title     = {360° {3D} Photos from a Single 360° Input Image},
  year      = {2025},
  _issn      = {1941-0506},
  _month     = may,
  number    = {5},
  pages     = {2426--2434},
  volume    = {31},
  abstract  = {360° images are a popular medium for bringing photography into virtual reality. While users can look in any direction by rotating their heads, 360° images ultimately look flat. That is because they lack depth information and thus cannot create motion parallax when translating the head. To achieve a fully immersive VR experience from a single 360° image, we introduce a novel method to upgrade 360° images to free-viewpoint renderings with 6 degrees of freedom. Alternative approaches reconstruct textured 3D geometry, which is fast to render but suffers from visible reconstruction artifacts, or use neural radiance fields that produce high-quality novel views but too slowly for VR applications. Our 360°3D photos build on 3D Gaussian splatting as the underlying scene representation to simultaneously achieve high visual quality and real-time rendering speed. To fill plausible content in previously unseen regions, we introduce a novel combination of latent diffusion inpainting and monocular depth estimation with Poisson-based blending. Our results demonstrate state-of-the-art visual and depth quality at rendering rates of 105 FPS per megapixel on a commodity GPU.},
  doi       = {10.1109/TVCG.2025.3549538},
  _url       = {https://manurare.github.io/3603dphoto/},
}

@InProceedings{ReyArYR2022,
  author    = {Manuel Rey-Area and Mingze Yuan and Christian Richardt},
  booktitle = CVPR,
  title     = {{360MonoDepth}: High-Resolution 360° Monocular Depth Estimation},
  year      = {2022},
  abstract  = {360° cameras can capture complete environments in a single shot, which makes 360° imagery alluring in many computer vision tasks. However, monocular depth estimation remains a challenge for 360° data, particularly for high resolutions like 2K (2048×1024) and beyond that are important for novel-view synthesis and virtual reality applications. Current CNN-based methods do not support such high resolutions due to limited GPU memory. In this work, we propose a flexible framework for monocular depth estimation from high- resolution 360° images using tangent images. We project the 360° input image onto a set of tangent planes that produce perspective views, which are suitable for the latest, most accurate state-of-the-art perspective monocular depth estimators. To achieve globally consistent disparity estimates, we recombine the individual depth estimates using deformable multi-scale alignment followed by gradient-domain blending. The result is a dense, high-resolution 360° depth map with a high level of detail, also for outdoor scenes which are not supported by existing methods.},
  arxiv     = {2111.15669},
  _url       = {https://manurare.github.io/360monodepth/},
}

@Unpublished{SabouJTHBSHTSFSS2026,
  author    = {Sara Sabour and Linyi Jin and Richard Tucker and Amir Hertz and Marcus Brubaker and Saurabh Saxena and Junhwa Hur and Andrea Tagliasacchi and Deqing Sun and David J. Fleet and Richard Szeliski and Noah Snavely},
  note      = {\href{https://arxiv.org/abs/2608.22039}{arXiv:2608.22039}},
  title     = {{ORBIT}++: Benchmarking {SfM} in the Wild with 360° Video},
  year      = {2026},
  abstract  = {Structure-from-Motion (SfM) is a cornerstone of 3D perception, yet current methods often fail when applied to complex videos involving challenging camera motions or dynamic scenes. Compounding the problem, the field lacks reliable ground-truth benchmarks for such difficult scenarios, making it hard to gauge real-world progress or to pinpoint where improvements are most needed. To address this gap, we introduce a new benchmark for evaluating camera pose estimation. Our key insight is to leverage online panoramic 360° video as a source of data from which to construct challenging clips, while still enabling robust ground-truth trajectory recovery. The panoramic nature of these videos provides richer visual context for tracking camera motion, even when parts of the view are affected by blur, motion, or dynamic objects. After tracking camera motion across full 360° videos, we crop and reproject selected portions to generate perspective-view clips that serve as our benchmark, called ORBIT. Experiments show that COLMAP, as well as recent optimization-based and feed-forward SfM methods struggle to accurately estimate camera poses on our benchmark. Hence, ORBIT provides a valuable testbed where researchers can meaningfully measure progress on truly challenging, real-world SfM problems.},
  arxiv     = {2608.22039},
  _url       = {https://arxiv.org/abs/2608.22039},
}

@InProceedings{ShabaHWLRLDLVRTZK2026,
  author    = {Ahan Shabanov and Peter Hedman and Ethan Weber and Zhengqin Li and Denis Rozumny and Gael Le Lan and Naina Dhingra and Lei Luo and Andrea Vedaldi and Christian Richardt and Andrea Tagliasacchi and Bo Zhu and Numair Khan},
  booktitle = ECCV,
  title     = {Free-Range {Gaussians}: Non-Grid-Aligned Generative {3D Gaussian} Reconstruction},
  year      = {2026},
  abstract  = {We present Free-Range Gaussians, a multi-view reconstruction method that predicts non-pixel, non-voxel-aligned 3D Gaussians from as few as four images. This is done through flow matching over Gaussian parameters. Our generative formulation of reconstruction allows the model to be supervised with non-grid-aligned 3D data, and enables it to synthesize plausible content in unobserved regions. Thus, it improves on prior methods that produce highly redundant grid-aligned Gaussians, and suffer from holes or blurry conditional means in unobserved regions. To handle the number of Gaussians needed for high-quality results, we introduce a hierarchical patching scheme to group spatially related Gaussians into joint transformer tokens, halving the sequence length while preserving structure. We further propose a timestep-weighted rendering loss during training, and photometric gradient guidance and classifier-free guidance at inference to improve fidelity. Experiments on Objaverse and Google Scanned Objects show consistent improvements over pixel and voxel-aligned methods while using significantly fewer Gaussians, with large gains when input views leave parts of the object unobserved.},
  arxiv     = {2604.04874},
  _url       = {https://free-range-gaussians.github.io},
}

@Article{SuALPBL2024,
  author    = {Jianlin Su and Murtadha Ahmed and Yu Lu and Shengfeng Pan and Wen Bo and Yunfeng Liu},
  title     = {{RoFormer}: Enhanced Transformer with Rotary Position Embedding},
  journal   = {Neurocomputing},
  year      = {2024},
  volume    = {568},
  pages     = {127063},
  _month     = feb,
  abstract  = {Position encoding recently has shown effective in the transformer architecture. It enables valuable supervision for dependency modeling between elements at different positions of the sequence. In this paper, we first investigate various methods to integrate positional information into the learning process of transformer-based language models. Then, we propose a novel method named Rotary Position Embedding(RoPE) to effectively leverage the positional information. Specifically, the proposed RoPE encodes the absolute position with a rotation matrix and meanwhile incorporates the explicit relative position dependency in self-attention formulation. Notably, RoPE enables valuable properties, including the flexibility of sequence length, decaying inter-token dependency with increasing relative distances, and the capability of equipping the linear self-attention with relative position encoding. Finally, we evaluate the enhanced transformer with rotary position embedding, also called RoFormer, on various long text classification benchmark datasets. Our experiments show that it consistently overcomes its alternatives. Furthermore, we provide a theoretical analysis to explain some experimental results. RoFormer is already integrated into Huggingface: \url https://huggingface.co/docs/transformers/model_doc/roformer.},
  arxiv     = {2104.09864},
  doi       = {10.1016/j.neucom.2023.127063},
  _issn      = {0925-2312},
  keywords  = {pre-trained language models, position information encoding, pre-training, natural language processing},
  _url       = {https://huggingface.co/docs/transformers/model_doc/roformer},
}

@InProceedings{TanYWHGLL2025,
  author    = {Jing Tan and Shuai Yang and Tong Wu and Jingwen He and Yuwei Guo and Ziwei Liu and Dahua Lin},
  title     = {Imagine360: Immersive 360 Video Generation from Perspective Anchor},
  booktitle = NeurIPS,
  year      = {2025},
  abstract  = {$360^\circ$ videos offer a hyper-immersive experience that allows the viewers to explore a dynamic scene from full 360 degrees. To achieve more user-friendly and personalized content creation in $360^\circ$ video format, we seek to lift standard perspective videos into $360^\circ$ equirectangular videos. To this end, we introduce Imagine360, the first perspective-to-$360^\circ$ video generation framework that creates high-quality $360^\circ$ videos with rich and diverse motion patterns from video anchors. Imagine360 learns fine-grained spherical visual and motion patterns from limited $360^\circ$ video data with several key designs. 1) Firstly we adopt the dual-branch design, including a perspective and a panorama video denoising branch to provide local and global constraints for $360^\circ$ video generation, with motion module and spatial LoRA layers fine-tuned on extended web $360^\circ$ videos. 2) Additionally, an antipodal mask is devised to capture long-range motion dependencies, enhancing the reversed camera motion between antipodal pixels across hemispheres. 3) To handle diverse perspective video inputs, we propose elevation-aware designs that adapt to varying video masking due to changing elevations across frames. Extensive experiments show Imagine360 achieves superior graphics quality and motion coherence among state-of-the-art $360^\circ$ video generation methods. We believe Imagine360 holds promise for advancing personalized, immersive $360^\circ$ video creation.},
  arxiv     = {2412.03552},
  _url       = {https://ys-imtech.github.io/projects/Imagine360},
}

@Unpublished{TanZLWLZ2026,
  author    = {Jiaming Tan and Mingliang Zhai and Zhen Li and Yuwei Wu and Chuanhao Li and Kaipeng Zhang},
  note      = {\href{https://arxiv.org/abs/2609.14462}{arXiv:2609.14462}},
  title     = {{AlayaVista}: Streaming World Modeling from Panoramic States to Perspective Video},
  year      = {2026},
  abstract  = {Interactive video world models must maintain broad scene context under camera motion while producing high-fidelity observations with low latency. Existing approaches face a representation trade-off: perspective models operate on local views and must preserve off-screen content over long rollouts, whereas broader spatial coverage is typically obtained by synthesizing full-sphere videos or constructing explicit 3D representations. Motivated by the complementary roles of global context and selective local acuity in visual perception, we present AlayaVista, a camera-controllable streaming video world model that decouples panoramic world evolution from perspective observation synthesis. Given a single perspective image, AlayaVista constructs a 360-degree scene prior using a pretrained panorama expansion model and then evolves the scene as a camera-conditioned panoramic latent state. A latent viewport renderer maps this state to the requested perspective video latents, while a perspective refiner restores details, suppresses artifacts, and performs super-resolution. To support efficient streaming, we adapt the panoramic generator to chunk-autoregressive generation and distill both panoramic generation and perspective refinement into few-step processes. To provide the supervision required by this design, we construct MUGEN, a large-scale real-world panoramic video dataset containing 1,318 hours of videos at resolutions of at least 4K, together with rich semantic and geometric annotations.},
  arxiv     = {2609.14462},
  _url       = {https://alaya-lab.github.io/AlayaVista},
}

@InProceedings{WangCZKSLBNVR2026,
  author    = {Jianyuan Wang and Minghao Chen and Shangzhan Zhang and Nikita Karaev and Johannes Schönberger and Patrick Labatut and Piotr Bojanowski and David Novotny and Andrea Vedaldi and Christian Rupprecht},
  title     = {{VGGT-Ω}},
  booktitle = CVPR,
  year      = {2026},
  abstract  = {Recent feed-forward reconstruction models, such as VGGT, have proven competitive with traditional optimization-based reconstructors while also providing geometry-aware features useful for other tasks. Here, we show that the quality of these models scales predictably with model and data size. We do so by introducing VGGT-$\Omega$, which substantially improves reconstruction accuracy, efficiency, and capabilities for both static and dynamic scenes. To enable training this model at an unprecedented scale, we introduce architectural changes that improve training efficiency, a high-quality data annotation pipeline that supports dynamic scenes, and a self-supervised learning protocol. We simplify VGGT's architecture by using a single dense prediction head with multi-task supervision and removing the expensive high-resolution convolutional layers. We also use registers to aggregate scene information into a compact representation and introduce register attention, which restricts inter-frame information exchange to these registers, in part replacing global attention. In this way, during training, VGGT-$\Omega$ uses only about 30% of the GPU memory of its predecessor, allowing us to train with 15x more supervised data than prior work and to leverage vast amounts of unlabeled video data. VGGT-$\Omega$ achieves strong results for reconstruction of static and dynamic scenes across multiple benchmarks, for example, improving over the previous best camera estimation accuracy on Sintel by 77%. We also show that the learned registers can improve vision-language-action models and support alignment with language, suggesting that reconstruction can be a powerful and scalable proxy task for spatial understanding. Project Page: http://vggt-omega.github.io/},
  arxiv     = {2605.15195},
  _url       = {http://vggt-omega.github.io/},
}

@InProceedings{WeberMKAZKR2026,
  author    = {Ethan Weber and Norman Müller and Yash Kant and Vasu Agrawal and Michael Zollhöfer and Angjoo Kanazawa and Christian Richardt},
  booktitle = Proc3DV,
  title     = {Fillerbuster: Multi-View Scene Completion for Casual Captures},
  year      = {2026},
  abstract  = {We present Fillerbuster, a method that completes unknown regions of a 3D scene by utilizing a novel large-scale multi-view latent diffusion transformer. Casual captures are often sparse and miss surrounding content behind objects or above the scene. Existing methods are not suitable for handling this challenge as they focus on making the known pixels look good with sparse-view priors, or on creating the missing sides of objects from just one or two photos. In reality, we often have hundreds of input frames and want to complete areas that are missing and unobserved from the input frames. Additionally, the images often do not have known camera parameters. Our solution is to train a generative model that can consume a large context of input frames while generating unknown target views and recovering image poses when desired. We show results where we complete partial captures on two existing datasets. We also present an uncalibrated scene completion task where our unified model predicts both poses and creates new content. Our model is the first to predict many images and poses together for scene completion.},
  arxiv     = {2502.05175},
  _url       = {https://ethanweber.me/fillerbuster/},
}

@InProceedings{WuWTFBS2026,
  author    = {Ziyi Wu and Daniel Watson and Andrea Tagliasacchi and David J. Fleet and Marcus A. Brubaker and Saurabh Saxena},
  title     = {{360Anything}: Geometry-Free Lifting of Images and Videos to 360°},
  booktitle = ECCV,
  year      = {2026},
  abstract  = {Lifting perspective images and videos to 360° panoramas enables immersive 3D world generation. Existing approaches often rely on explicit geometric alignment between the perspective and the equirectangular projection (ERP) space. Yet, this requires known camera metadata, obscuring the application to in-the-wild data where such calibration is typically absent or noisy. We propose 360Anything, a geometry-free framework built upon pre-trained diffusion transformers. By treating the perspective input and the panorama target simply as token sequences, 360Anything learns the perspective-to-equirectangular mapping in a purely data-driven way, eliminating the need for camera information. Our approach achieves state-of-the-art performance on both image and video perspective-to-360° generation, outperforming prior works that use ground-truth camera information. We also trace the root cause of the seam artifacts at ERP boundaries to zero-padding in the VAE encoder, and introduce Circular Latent Encoding to facilitate seamless generation. Finally, we show competitive results in zero-shot camera FoV and orientation estimation benchmarks, demonstrating 360Anything's deep geometric understanding and broader utility in computer vision tasks. Additional results are available at https://360anything.github.io/.},
  arxiv     = {2601.16192},
  _url       = {https://360anything.github.io/},
}

@InProceedings{YangTZWWLL2025,
  author    = {Shuai Yang and Jing Tan and Mengchen Zhang and Tong Wu and Gordon Wetzstein and Ziwei Liu and Dahua Lin},
  title     = {{LayerPano3D}: Layered {3D} Panorama for Hyper-Immersive Scene Generation},
  booktitle = SIGGRAPHConf,
  year      = {2025},
  abstract  = {3D immersive scene generation is a challenging yet critical task in computer vision and graphics. A desired virtual 3D scene should 1) exhibit omnidirectional view consistency, and 2) allow for free exploration in complex scene hierarchies. Existing methods either rely on successive scene expansion via inpainting or employ panorama representation to represent large FOV scene environments. However, the generated scene suffers from semantic drift during expansion and is unable to handle occlusion among scene hierarchies. To tackle these challenges, we introduce LayerPano3D, a novel framework for full-view, explorable panoramic 3D scene generation from a single text prompt. Our key insight is to decompose a reference 2D panorama into multiple layers at different depth levels, where each layer reveals the unseen space from the reference views via diffusion prior. LayerPano3D comprises multiple dedicated designs: 1) we introduce a novel text-guided anchor view synthesis pipeline for high-quality, consistent panorama generation. 2) We pioneer the Layered 3D Panorama as underlying representation to manage complex scene hierarchies and lift it into 3D Gaussians to splat detailed 360-degree omnidirectional scenes with unconstrained viewing paths. Extensive experiments demonstrate that our framework generates state-of-the-art 3D panoramic scene in both full view consistency and immersive exploratory experience. We believe that LayerPano3D holds promise for advancing 3D panoramic scene creation with numerous applications.},
  arxiv     = {2408.13252},
  doi       = {10.1145/3721238.3730643},
  _url       = {https://ys-imtech.github.io/projects/LayerPano3D/},
}

@InProceedings{YuHXS2025,
  author    = {Mark Yu and Wenbo Hu and Jinbo Xing and Ying Shan},
  title     = {{TrajectoryCrafter}: Redirecting Camera Trajectory for Monocular Videos via Diffusion Models},
  booktitle = ICCV,
  year      = {2025},
  abstract  = {We present TrajectoryCrafter, a novel approach to redirect camera trajectories for monocular videos. By disentangling deterministic view transformations from stochastic content generation, our method achieves precise control over user-specified camera trajectories. We propose a novel dual-stream conditional video diffusion model that concurrently integrates point cloud renders and source videos as conditions, ensuring accurate view transformations and coherent 4D content generation. Instead of leveraging scarce multi-view videos, we curate a hybrid training dataset combining web-scale monocular videos with static multi-view datasets, by our innovative double-reprojection strategy, significantly fostering robust generalization across diverse scenes. Extensive evaluations on multi-view and large-scale monocular videos demonstrate the superior performance of our method.},
  arxiv     = {2503.05638},
  _url       = {https://trajectorycrafter.github.io/},
}

@Article{YuXYHLHGWST2026,
  author    = {Wangbo Yu and Jinbo Xing and Li Yuan and Wenbo Hu and Xiaoyu Li and Zhipeng Huang and Xiangjun Gao and Tien-Tsin Wong and Ying Shan and Yonghong Tian},
  journal   = PAMI,
  title     = {{ViewCrafter}: Taming Video Diffusion Models for High-fidelity Novel View Synthesis},
  year      = {2026},
  number    = {12},
  pages     = {16286--16303},
  volume    = {48},
  abstract  = {Despite recent advancements in neural 3D reconstruction, the dependence on dense multi-view captures restricts their broader applicability. In this work, we propose \textbfViewCrafter, a novel method for synthesizing high-fidelity novel views of generic scenes from single or sparse images with the prior of video diffusion model. Our method takes advantage of the powerful generation capabilities of video diffusion model and the coarse 3D clues offered by point-based representation to generate high-quality video frames with precise camera pose control. To further enlarge the generation range of novel views, we tailored an iterative view synthesis strategy together with a camera trajectory planning algorithm to progressively extend the 3D clues and the areas covered by the novel views. With ViewCrafter, we can facilitate various applications, such as immersive experiences with real-time rendering by efficiently optimizing a 3D-GS representation using the reconstructed 3D points and the generated novel views, and scene-level text-to-3D generation for more imaginative content creation. Extensive experiments on diverse datasets demonstrate the strong generalization capability and superior performance of our method in synthesizing high-fidelity and consistent novel views.},
  arxiv     = {2409.02048},
  doi       = {10.1109/TPAMI.2025.3613256},
  _url       = {https://drexubery.github.io/ViewCrafter/},
}

@InProceedings{ZhangHHCLDH2025,
  author    = {Zhaoyang Zhang and Yannick Hold-Geoffroy and Miloš Hašan and Ziwen Chen and Fujun Luan and Julie Dorsey and Yiwei Hu},
  title     = {Generating 360° Video is What You Need For a {3D} Scene},
  booktitle = SIGAsiaConf,
  year      = {2025},
  abstract  = {Scene-level 3D generation is a challenging research topic, with most existing methods generating only partial scenes and offering limited navigational freedom. We introduce WorldPrompter, a novel generative pipeline for synthesizing traversable 3D scenes from text prompts. We leverage panoramic videos as an intermediate representation to model the 360° details of a scene. WorldPrompter incorporates a conditional 360° panoramic video generator, capable of producing a 128-frame video that simulates a person walking through and capturing a virtual environment. The resulting video is then reconstructed as Gaussian splats by a fast feedforward 3D reconstructor, enabling a true walkable experience within the 3D scene. Experiments demonstrate that our panoramic video generation model achieves convincing view consistency across frames, enabling high-quality panoramic Gaussian splat reconstruction and facilitating traversal over an area of the scene. Qualitative and quantitative results also show it outperforms the state-of-the-art 360° video generators and 3D scene generation models.},
  arxiv     = {2504.02045},
  doi       = {10.1145/3757377.3763876},
  _url       = {https://arxiv.org/abs/2504.02045},
}

@InProceedings{ZhangLWCGPC2026,
  author        = {Cheng Zhang and Boying Li and Meng Wei and Yan-Pei Cao and Camilo Cruz Gambardella and Dinh Phung and Jianfei Cai},
  title         = {Unified Camera Positional Encoding for Controlled Video Generation},
  booktitle     = CVPR,
  year          = {2026},
  abstract      = {Transformers have emerged as a universal backbone across 3D perception, video generation, and world models for autonomous driving and embodied AI, where understanding camera geometry is essential for grounding visual observations in three-dimensional space. However, existing camera encoding methods often rely on simplified pinhole assumptions, restricting generalization across the diverse intrinsics and lens distortions in real-world cameras. We introduce Relative Ray Encoding, a geometry-consistent representation that unifies complete camera information, including 6-DoF poses, intrinsics, and lens distortions. To evaluate its capability under diverse controllability demands, we adopt camera-controlled text-to-video generation as a testbed task. Within this setting, we further identify pitch and roll as two components effective for Absolute Orientation Encoding, enabling full control over the initial camera orientation. Together, these designs form UCPE (Unified Camera Positional Encoding), which integrates into a pretrained video Diffusion Transformer through a lightweight spatial attention adapter, adding less than 1% trainable parameters while achieving state-of-the-art camera controllability and visual fidelity. To facilitate systematic training and evaluation, we construct a large video dataset covering a wide range of camera motions and lens types. Extensive experiments validate the effectiveness of UCPE in camera-controllable video generation and highlight its potential as a general camera representation for Transformers across future multi-view, video, and 3D tasks. Code will be available at https://github.com/chengzhag/UCPE.},
  arxiv         = {2512.07237},
  _url           = {https://chengzhag.github.io/publication/ucpe/},
}

@InProceedings{ZhouFXCCBYWK2024,
  author    = {Shijie Zhou and Zhiwen Fan and Dejia Xu and Haoran Chang and Pradyumna Chari and Tejas Bharadwaj and Suya You and Zhangyang Wang and Achuta Kadambi},
  title     = {{DreamScene360}: Unconstrained Text-to-{3D} Scene Generation with Panoramic {Gaussian} Splatting},
  booktitle = ECCV,
  year      = {2024},
  abstract  = {The increasing demand for virtual reality applications has highlighted the significance of crafting immersive 3D assets. We present a text-to-3D 360° scene generation pipeline that facilitates the creation of comprehensive 360° scenes for in-the-wild environments in a matter of minutes. Our approach utilizes the generative power of a 2D diffusion model and prompt self-refinement to create a high-quality and globally coherent panoramic image. This image acts as a preliminary "flat" (2D) scene representation. Subsequently, it is lifted into 3D Gaussians, employing splatting techniques to enable real-time exploration. To produce consistent 3D geometry, our pipeline constructs a spatially coherent structure by aligning the 2D monocular depth into a globally optimized point cloud. This point cloud serves as the initial state for the centroids of 3D Gaussians. In order to address invisible issues inherent in single-view inputs, we impose semantic and geometric constraints on both synthesized and input camera views as regularizations. These guide the optimization of Gaussians, aiding in the reconstruction of unseen regions. In summary, our method offers a globally consistent 3D scene within a 360° perspective, providing an enhanced immersive experience over existing techniques. Project website at: http://dreamscene360.github.io/},
  arxiv     = {2404.06903},
  _url       = {http://dreamscene360.github.io/},
}

@InProceedings{ZhouGVVYBTRJ2025,
  author    = {Jensen Zhou and Hang Gao and Vikram Voleti and Aaryaman Vasishta and Chun-Han Yao and Mark Boss and Philip Torr and Christian Rupprecht and Varun Jampani},
  booktitle = ICCV,
  title     = {Stable Virtual Camera: Generative View Synthesis with Diffusion Models},
  year      = {2025},
  pages     = {12405--12414},
  abstract  = {We present Stable Virtual Camera (Seva), a generalist diffusion model that creates novel views of a scene, given any number of input views and target cameras. Existing works struggle to generate either large viewpoint changes or temporally smooth samples, while relying on specific task configurations. Our approach overcomes these limitations through simple model design, optimized training recipe, and flexible sampling strategy that generalize across view synthesis tasks at test time. As a result, our samples maintain high consistency without requiring additional 3D representation-based distillation, thus streamlining view synthesis in the wild. Furthermore, we show that our method can generate high-quality videos lasting up to half a minute with seamless loop closure. Extensive benchmarking demonstrates that Seva outperforms existing methods across different datasets and settings.},
  arxiv     = {2503.14489},
  doi       = {10.1109/ICCV51701.2025.01153},
  _url       = {https://stable-virtual-camera.github.io/},
}

@String(PAMI = {IEEE Trans. Pattern Anal. Mach. Intell.})

@String(CVPR= {IEEE Conf. Comput. Vis. Pattern Recog.})

@String(ICCV= {Int. Conf. Comput. Vis.})

@String(ECCV= {Eur. Conf. Comput. Vis.})

@String(NIPS= {Adv. Neural Inform. Process. Syst.})

@String(TOG= {ACM Trans. Graph.})

@String(TIP  = {IEEE Trans. Image Process.})

@String(TVCG  = {IEEE Trans. Vis. Comput. Graph.})

@String(ACMMM= {ACM Int. Conf. Multimedia})

@String(ICLR = {Int. Conf. Learn. Represent.})

@String(AAAI = {AAAI})

@String(VR   = {Vis. Res.})

@String(CVPR  = {CVPR})

@String(ICCV  = {ICCV})

@String(ECCV  = {ECCV})

@String(NIPS  = {NeurIPS})

@String(ACMMM = {ACM MM})

@String(ICLR  = {ICLR})

@unpublished{blattmann2023svd,
  title={Stable {Video} {Diffusion}: Scaling Latent Video Diffusion Models to Large Datasets},
  author={Andreas Blattmann and Tim Dockhorn and Sumith Kulal and Daniel Mendelevitch and Maciej Kilian and Dominik Lorenz and Yam Levi and Zion English and Vikram Voleti and Adam Letts and Varun Jampani and Robin Rombach},
  note={\href{https://arxiv.org/abs/2311.15127}{arXiv:2311.15127}},
  year={2023},
  arxiv={2311.15127}
}

@inproceedings{yang2025cogvideox,
  title={{CogVideoX}: Text-to-Video Diffusion Models with An Expert Transformer},
  author={Zhuoyi Yang and Jiayan Teng and Wendi Zheng and Ming Ding and Shiyu Huang and Jiazheng Xu and Yuanming Yang and Wenyi Hong and Xiaohan Zhang and Guanyu Feng and Da Yin and Yuxuan Zhang and Weihan Wang and Yean Cheng and Bin Xu and Xiaotao Gu and Yuxiao Dong and Jie Tang},
  booktitle=ICLR,
  year={2025}
}

@unpublished{kong2024hunyuanvideo,
  title={{HunyuanVideo}: A Systematic Framework For Large Video Generative Models},
  author={Weijie Kong and Qi Tian and Zijian Zhang and Rox Min and Zuozhuo Dai and Jin Zhou and Jiangfeng Xiong and Xin Li and Bo Wu and Jianwei Zhang and Kathrina Wu and Qin Lin and Junkun Yuan and Yanxin Long and Aladdin Wang and Andong Wang and Changlin Li and Duojun Huang and Fang Yang and Hao Tan and Hongmei Wang and Jacob Song and Jiawang Bai and Jianbing Wu and Jinbao Xue and Joey Wang and Kai Wang and Mengyang Liu and Pengyu Li and Shuai Li and Weiyan Wang and Wenqing Yu and Xinchi Deng and Yang Li and Yi Chen and Yutao Cui and Yuanbo Peng and Zhentao Yu and Zhiyu He and Zhiyong Xu and Zixiang Zhou and Zunnan Xu and Yangyu Tao and Qinglin Lu and Songtao Liu and Dax Zhou and Hongfa Wang and Yong Yang and Di Wang and Yuhong Liu and Jie Jiang and Caesar Zhong},
  note={\href{https://arxiv.org/abs/2412.03603}{arXiv:2412.03603}},
  year={2024},
  arxiv={2412.03603}
}

@inproceedings{peebles2023dit,
  title={Scalable Diffusion Models with Transformers},
  author={William Peebles and Saining Xie},
  booktitle=ICCV,
  year={2023}
}

@inproceedings{lipman2023flow,
  title={Flow Matching for Generative Modeling},
  author={Yaron Lipman and Ricky T. Q. Chen and Heli Ben-Hamu and Maximilian Nickel and Matt Le},
  booktitle=ICLR,
  year={2023}
}

@inproceedings{liu2023rectified,
  title={Flow {Straight} and {Fast}: Learning to Generate and Transfer Data with Rectified Flow},
  author={Xingchao Liu and Chengyue Gong and Qiang Liu},
  booktitle=ICLR,
  year={2023}
}

@inproceedings{chen2024diffusionforcing,
  title={Diffusion {Forcing}: Next-token Prediction Meets Full-Sequence Diffusion},
  author={Boyuan Chen and Diego Mart{\'\i} Mons{\'o} and Yilun Du and Max Simchowitz and Russ Tedrake and Vincent Sitzmann},
  booktitle=NIPS,
  year={2024}
}

@inproceedings{huang2025selfforcing,
  title={Self {Forcing}: Bridging the Train-Test Gap in Autoregressive Video Diffusion},
  author={Xun Huang and Zhengqi Li and Guande He and Mingyuan Zhou and Eli Shechtman},
  booktitle=NIPS,
  year={2025}
}

@inproceedings{yin2025causvid,
  title={From Slow Bidirectional to Fast Autoregressive Video Diffusion Models},
  author={Tianwei Yin and Qiang Zhang and Richard Zhang and William T. Freeman and Fr{\'e}do Durand and Eli Shechtman and Xun Huang},
  booktitle=CVPR,
  year={2025}
}

@inproceedings{yin2024dmd,
  title={One-step Diffusion with Distribution Matching Distillation},
  author={Tianwei Yin and Micha{\"e}l Gharbi and Richard Zhang and Eli Shechtman and Fr{\'e}do Durand and William T. Freeman and Taesung Park},
  booktitle=CVPR,
  year={2024}
}

@inproceedings{yin2024dmd2,
  title={Improved Distribution Matching Distillation for Fast Image Synthesis},
  author={Tianwei Yin and Micha{\"e}l Gharbi and Taesung Park and Richard Zhang and Eli Shechtman and Fr{\'e}do Durand and William T. Freeman},
  booktitle=NIPS,
  year={2024}
}

@inproceedings{cui2025selfforcingpp,
  title={{Self-Forcing++}: Towards Minute-Scale High-Quality Video Generation},
  author={Justin Cui and Jie Wu and Ming Li and Tao Yang and Xiaojie Li and Rui Wang and Andrew Bai and Yuanhao Ban and Cho-Jui Hsieh},
  booktitle=ICLR,
  year={2026}
}

@inproceedings{liu2025rollingforcing,
  title={Rolling {Forcing}: Autoregressive Long Video Diffusion in Real Time},
  author={Kunhao Liu and Wenbo Hu and Jiale Xu and Ying Shan and Shijian Lu},
  booktitle=ICLR,
  year={2026}
}

@inproceedings{yang2025longlive,
  title={{LongLive}: Real-time Interactive Long Video Generation},
  author={Shuai Yang and Wei Huang and Ruihang Chu and Yicheng Xiao and Yuyang Zhao and Xianbang Wang and Muyang Li and Enze Xie and Yingcong Chen and Yao Lu and Song Han and Yukang Chen},
  booktitle=ICLR,
  year={2026}
}

@inproceedings{zhang2025framepack,
  title={Frame Context Packing and Drift Prevention in Next-Frame-Prediction Video Diffusion Models},
  author={Lvmin Zhang and Shengqu Cai and Muyang Li and Gordon Wetzstein and Maneesh Agrawala},
  booktitle=NIPS,
  year={2025}
}

@unpublished{teng2025magi,
  title={{MAGI-1}: Autoregressive Video Generation at Scale},
  author={{Sand.ai} and Hansi Teng and Hongyu Jia and Lei Sun and Lingzhi Li and Maolin Li and Mingqiu Tang and Shuai Han and Tianning Zhang and W. Q. Zhang and Weifeng Luo and Xiaoyang Kang and Yuchen Sun and Yue Cao and Yunpeng Huang and Yutong Lin and Yuxin Fang and Zewei Tao and Zheng Zhang and Zhongshu Wang and Zixun Liu and Dai Shi and Guoli Su and Hanwen Sun and Hong Pan and Jie Wang and Jiexin Sheng and Min Cui and Min Hu and Ming Yan and Shucheng Yin and Siran Zhang and Tingting Liu and Xianping Yin and Xiaoyu Yang and Xin Song and Xuan Hu and Yankai Zhang and Yuqiao Li},
  note={\href{https://arxiv.org/abs/2505.13211}{arXiv:2505.13211}},
  year={2025},
  arxiv={2505.13211}
}

@unpublished{chen2025skyreels,
  title={{SkyReels-V2}: Infinite-length Film Generative Model},
  author={Guibin Chen and Dixuan Lin and Jiangping Yang and Chunze Lin and Junchen Zhu and Mingyuan Fan and Hao Zhang and Sheng Chen and Zheng Chen and Chengcheng Ma and Weiming Xiong and Wei Wang and Nuo Pang and Kang Kang and Zhiheng Xu and Yuzhe Jin and Yupeng Liang and Yubing Song and Peng Zhao and Boyuan Xu and Di Qiu and Debang Li and Zhengcong Fei and Yang Li and Yahui Zhou},
  note={\href{https://arxiv.org/abs/2504.13074}{arXiv:2504.13074}},
  year={2025},
  arxiv={2504.13074}
}

@inproceedings{xiao2024streamingllm,
  title={Efficient Streaming Language Models with Attention Sinks},
  author={Guangxuan Xiao and Yuandong Tian and Beidi Chen and Song Han and Mike Lewis},
  booktitle=ICLR,
  year={2024}
}

@inproceedings{xiao2025worldmem,
  title={{WorldMem}: Long-term Consistent World Simulation with Memory},
  author={Zeqi Xiao and Yushi Lan and Yifan Zhou and Wenqi Ouyang and Shuai Yang and Yanhong Zeng and Xingang Pan},
  booktitle=NIPS,
  year={2025}
}

@inproceedings{yu2025contextasmemory,
  title={Context as {Memory}: Scene-Consistent Interactive Long Video Generation with Memory Retrieval},
  author={Jiwen Yu and Jianhong Bai and Yiran Qin and Quande Liu and Xintao Wang and Pengfei Wan and Di Zhang and Xihui Liu},
  booktitle={SIGGRAPH Asia},
  year={2025}
}

@inproceedings{li2025vmem,
  title={{VMem}: Consistent Interactive Video Scene Generation with Surfel-Indexed View Memory},
  author={Runjia Li and Philip Torr and Andrea Vedaldi and Tomas Jakab},
  booktitle=ICCV,
  year={2025}
}

@inproceedings{wang2024motionctrl,
  title={{MotionCtrl}: A Unified and Flexible Motion Controller for Video Generation},
  author={Zhouxia Wang and Ziyang Yuan and Xintao Wang and Yaowei Li and Tianshui Chen and Menghan Xia and Ping Luo and Ying Shan},
  booktitle={SIGGRAPH},
  year={2024}
}

@unpublished{xu2024camco,
  title={{CamCo}: Camera-Controllable {3D}-Consistent Image-to-Video Generation},
  author={Dejia Xu and Weili Nie and Chao Liu and Sifei Liu and Jan Kautz and Zhangyang Wang and Arash Vahdat},
  note={\href{https://arxiv.org/abs/2406.02509}{arXiv:2406.02509}},
  year={2024},
  arxiv={2406.02509}
}

@inproceedings{bahmani2025vd3d,
  title={{VD3D}: Taming Large Video Diffusion Transformers for {3D} Camera Control},
  author={Sherwin Bahmani and Ivan Skorokhodov and Aliaksandr Siarohin and Willi Menapace and Guocheng Qian and Michael Vasilkovsky and Hsin-Ying Lee and Chaoyang Wang and Jiaxu Zou and Andrea Tagliasacchi and David B. Lindell and Sergey Tulyakov},
  booktitle=ICLR,
  year={2025}
}

@inproceedings{bahmani2025ac3d,
  title={{AC3D}: Analyzing and Improving {3D} Camera Control in Video Diffusion Transformers},
  author={Sherwin Bahmani and Ivan Skorokhodov and Guocheng Qian and Aliaksandr Siarohin and Willi Menapace and Andrea Tagliasacchi and David B. Lindell and Sergey Tulyakov},
  booktitle=CVPR,
  year={2025}
}

@inproceedings{li2025prope,
  title={Cameras as Relative Positional Encoding},
  author={Ruilong Li and Brent Yi and Junchen Liu and Hang Gao and Yi Ma and Angjoo Kanazawa},
  booktitle=NIPS,
  year={2025}
}

@inproceedings{ren2025gen3c,
  title={{GEN3C}: {3D}-Informed World-Consistent Video Generation with Precise Camera Control},
  author={Xuanchi Ren and Tianchang Shen and Jiahui Huang and Huan Ling and Yifan Lu and Merlin Nimier-David and Thomas M{\"u}ller and Alexander Keller and Sanja Fidler and Jun Gao},
  booktitle=CVPR,
  year={2025}
}

@inproceedings{cao2025uni3c,
  title={{Uni3C}: Unifying Precisely {3D}-Enhanced Camera and Human Motion Controls for Video Generation},
  author={Chenjie Cao and Jingkai Zhou and Shikai Li and Jingyun Liang and Chaohui Yu and Fan Wang and Xiangyang Xue and Yanwei Fu},
  booktitle={SIGGRAPH Asia},
  year={2025}
}

@inproceedings{gao2024cat3d,
  title={{CAT3D}: Create Anything in {3D} with Multi-View Diffusion Models},
  author={Ruiqi Gao and Aleksander Ho{\l}y{\'n}ski and Philipp Henzler and Arthur Brussee and Ricardo Martin-Brualla and Pratul Srinivasan and Jonathan T. Barron and Ben Poole},
  booktitle=NIPS,
  year={2024}
}

@inproceedings{lin2026vista4d,
  title={{Vista4D}: Video Reshooting with {4D} Point Clouds},
  author={Kuan Heng Lin and Zhizheng Liu and Pablo Salamanca and Yash Kant and Ryan Burgert and Yuancheng Xu and Koichi Namekata and Yiwei Zhao and Bolei Zhou and Micah Goldblum and Paul Debevec and Ning Yu},
  booktitle=CVPR,
  year={2026}
}

@inproceedings{chen2026anyrecon,
  title={{AnyRecon}: Arbitrary-View {3D} Reconstruction with Video Diffusion Model},
  author={Chen, Yutian and Guo, Shi and Jin, Renbiao and Yang, Tianshuo and Cai, Xin and Luo, Yawen and Yang, Mingxin and Yu, Mulin and Xu, Linning and Xue, Tianfan},
  booktitle={SIGGRAPH Asia},
  year={2026}
}

@inproceedings{vuong2026fixanything,
  title={{FixAnything}: {3D}-Consistent Rendering Refinement via Video Generative Priors},
  author={Khiem Vuong and Deva Ramanan and Srinivasa Narasimhan},
  booktitle=ECCV,
  year={2026}
}

@inproceedings{wu2025difix3d,
  title={{Difix3D+}: Improving {3D} Reconstructions with Single-Step Diffusion Models},
  author={Jay Zhangjie Wu and Yuxuan Zhang and Haithem Turki and Xuanchi Ren and Jun Gao and Mike Zheng Shou and Sanja Fidler and Zan Gojcic and Huan Ling},
  booktitle=CVPR,
  year={2025}
}

@inproceedings{wu2025genfusion,
  title={{GenFusion}: Closing the Loop between Reconstruction and Generation via Videos},
  author={Sibo Wu and Congrong Xu and Binbin Huang and Andreas Geiger and Anpei Chen},
  booktitle=CVPR,
  year={2025}
}

@inproceedings{fischer2025flowr,
  title={{FlowR}: Flowing from Sparse to Dense {3D} Reconstructions},
  author={Tobias Fischer and Samuel Rota Bul{\`o} and Yung-Hsu Yang and Nikhil Keetha and Lorenzo Porzi and Norman M{\"u}ller and Katja Schwarz and Jonathon Luiten and Marc Pollefeys and Peter Kontschieder},
  booktitle=ICCV,
  year={2025}
}

@inproceedings{liu2024gsenhancer,
  title={{3DGS-Enhancer}: Enhancing Unbounded {3D} {Gaussian} Splatting with View-consistent {2D} Diffusion Priors},
  author={Xi Liu and Chaoyi Zhou and Siyu Huang},
  booktitle=NIPS,
  year={2024}
}

@inproceedings{wu2024reconfusion,
  title={{ReconFusion}: {3D} Reconstruction with Diffusion Priors},
  author={Rundi Wu and Ben Mildenhall and Philipp Henzler and Keunhong Park and Ruiqi Gao and Daniel Watson and Pratul P. Srinivasan and Dor Verbin and Jonathan T. Barron and Ben Poole and Aleksander Ho{\l}y{\'n}ski},
  booktitle=CVPR,
  year={2024}
}

@inproceedings{wang2024_360dvd,
  title={{360DVD}: Controllable Panorama Video Generation with {360}-Degree Video Diffusion Model},
  author={Qian Wang and Weiqi Li and Chong Mou and Xinhua Cheng and Jian Zhang},
  booktitle=CVPR,
  year={2024}
}

@unpublished{xie2025videopanda,
  title={{VideoPanda}: Video Panoramic Diffusion with Multi-view Attention},
  author={Kevin Xie and Amirmojtaba Sabour and Jiahui Huang and Despoina Paschalidou and Greg Klar and Umar Iqbal and Sanja Fidler and Xiaohui Zeng},
  note={\href{https://arxiv.org/abs/2504.11389}{arXiv:2504.11389}},
  year={2025},
  arxiv={2504.11389}
}

@inproceedings{liu2025dynamicscaler,
  title={{DynamicScaler}: Seamless and Scalable Video Generation for Panoramic Scenes},
  author={Jinxiu Liu and Shaoheng Lin and Yinxiao Li and Ming-Hsuan Yang},
  booktitle=CVPR,
  year={2025}
}

@inproceedings{zhou2025holotime,
  title={{HoloTime}: Taming Video Diffusion Models for Panoramic {4D} Scene Generation},
  author={Haiyang Zhou and Wangbo Yu and Jiawen Guan and Xinhua Cheng and Yonghong Tian and Li Yuan},
  booktitle=ACMMM,
  year={2025}
}

@unpublished{yang2025matrix3d,
  title={{Matrix-3D}: Omnidirectional Explorable {3D} World Generation},
  author={Zhongqi Yang and Wenhang Ge and Yuqi Li and Jiaqi Chen and Haoyuan Li and Mengyin An and Fei Kang and Hua Xue and Baixin Xu and Yuyang Yin and Eric Li and Yang Liu and Yikai Wang and Hao-Xiang Guo and Yahui Zhou},
  note={\href{https://arxiv.org/abs/2508.08086}{arXiv:2508.08086}},
  year={2025},
  arxiv={2508.08086}
}

@unpublished{hunyuanworld2025,
  title={{HunyuanWorld} {1.0}: Generating Immersive, Explorable, and Interactive {3D} Worlds from Words or Pixels},
  author={{HunyuanWorld Team} and Zhenwei Wang and Yuhao Liu and Junta Wu and Zixiao Gu and Haoyuan Wang and Xuhui Zuo and Tianyu Huang and Wenhuan Li and Sheng Zhang and Yihang Lian and Yulin Tsai and Lifu Wang and Sicong Liu and Puhua Jiang and Xianghui Yang and Dongyuan Guo and Yixuan Tang and Xinyue Mao and Jiaao Yu and Junlin Yu and Jihong Zhang and Meng Chen and Liang Dong and Yiwen Jia and Chao Zhang and Yonghao Tan and Hao Zhang and Zheng Ye and Peng He and Runzhou Wu and Minghui Chen and Zhan Li and Wangchen Qin and Lei Wang and Yifu Sun and Lin Niu and Xiang Yuan and Xiaofeng Yang and Yingping He and Jie Xiao and Yangyu Tao and Jianchen Zhu and Jinbao Xue and Kai Liu and Chongqing Zhao and Xinming Wu and Tian Liu and Peng Chen and Di Wang and Yuhong Liu and Linus and Jie Jiang and Tengfei Wang and Chunchao Guo},
  note={\href{https://arxiv.org/abs/2507.21809}{arXiv:2507.21809}},
  year={2025},
  arxiv={2507.21809}
}

@inproceedings{zhang2024panfusion,
  title={Taming {Stable Diffusion} for Text to {360$^\circ$} Panorama Image Generation},
  author={Cheng Zhang and Qianyi Wu and Camilo Cruz Gambardella and Xiaoshui Huang and Dinh Phung and Wanli Ouyang and Jianfei Cai},
  booktitle=CVPR,
  year={2024}
}

@inproceedings{tang2023mvdiffusion,
  title={{MVDiffusion}: Enabling Holistic Multi-view Image Generation with Correspondence-Aware Diffusion},
  author={Shitao Tang and Fuyang Zhang and Jiacheng Chen and Peng Wang and Yasutaka Furukawa},
  booktitle=NIPS,
  year={2023}
}

@inproceedings{ye2024diffpano,
  title={{DiffPano}: Scalable and Consistent Text to Panorama Generation with Spherical Epipolar-Aware Diffusion},
  author={Weicai Ye and Chenhao Ji and Zheng Chen and Junyao Gao and Xiaoshui Huang and Song-Hai Zhang and Wanli Ouyang and Tong He and Cairong Zhao and Guofeng Zhang},
  booktitle=NIPS,
  year={2024}
}

@inproceedings{paliwal2025panodreamer,
  title={{PanoDreamer}: Optimization-Based Single Image to {360} {3D} Scene With Diffusion},
  author={Avinash Paliwal and Xilong Zhou and Andrii Tsarov and Nima Khademi Kalantari},
  booktitle={SIGGRAPH Asia},
  year={2025}
}

@inproceedings{xia2025panowan,
  title={{PanoWan}: Lifting Diffusion Video Generation Models to {360$^\circ$} with Latitude/Longitude-aware Mechanisms},
  author={Yifei Xia and Shuchen Weng and Siqi Yang and Jingqi Liu and Chengxuan Zhu and Minggui Teng and Zijian Jia and Han Jiang and Boxin Shi},
  booktitle=NIPS,
  year={2025}
}

@inproceedings{zhang2026panflow,
  title={{PanFlow}: Decoupled Motion Control for Panoramic Video Generation},
  author={Cheng Zhang and Hanwen Liang and Donny Y. Chen and Qianyi Wu and Konstantinos N. Plataniotis and Camilo Cruz Gambardella and Jianfei Cai},
  booktitle=AAAI,
  year={2026}
}

@inproceedings{ji2025campvg,
  title={{CamPVG}: Camera-Controlled Panoramic Video Generation with Epipolar-Aware Diffusion},
  author={Chenhao Ji and Chaohui Yu and Junyao Gao and Fan Wang and Cairong Zhao},
  booktitle={SIGGRAPH Asia},
  year={2025}
}

@inproceedings{tan2026mugen,
  title={{MUGEN}: Interactive Panoramic World Exploration via Camera Control},
  author={Jiaming Tan and Zhen Li and Shuwei Shi and Minggui Teng and Siqi Yang and Yuwei Wu and Bo Zheng and Chuanhao Li and Kaipeng Zhang},
  booktitle={SIGGRAPH Asia},
  year={2026}
}

@inproceedings{keetha2026mapanything,
  title={{MapAnything}: Universal Feed-Forward Metric {3D} Reconstruction},
  author={Nikhil Keetha and Norman M{\"u}ller and Johannes Sch{\"o}nberger and Lorenzo Porzi and Yuchen Zhang and Tobias Fischer and Arno Knapitsch and Duncan Zauss and Ethan Weber and Nelson Antunes and Jonathon Luiten and Manuel Lopez-Antequera and Samuel Rota Bul{\`o} and Christian Richardt and Deva Ramanan and Sebastian Scherer and Peter Kontschieder},
  booktitle={3DV},
  year={2026}
}

@inproceedings{wang2025vggt,
  title={{VGGT}: Visual Geometry Grounded Transformer},
  author={Jianyuan Wang and Minghao Chen and Nikita Karaev and Andrea Vedaldi and Christian Rupprecht and David Novotny},
  booktitle=CVPR,
  year={2025}
}

@article{kerbl2023gaussians,
  title={{3D Gaussian} Splatting for Real-Time Radiance Field Rendering},
  author={Bernhard Kerbl and Georgios Kopanas and Thomas Leimk{\"u}hler and George Drettakis},
  journal=TOG,
  volume={42},
  number={4},
  pages={139:1--14},
  year={2023},
  doi={10.1145/3592433}
}

@inproceedings{mildenhall2020nerf,
  title={{NeRF}: Representing Scenes as Neural Radiance Fields for View Synthesis},
  author={Ben Mildenhall and Pratul P. Srinivasan and Matthew Tancik and Jonathan T. Barron and Ravi Ramamoorthi and Ren Ng},
  booktitle=ECCV,
  year={2020}
}

@inproceedings{yeshwanth2023scannetpp,
  title={{ScanNet++}: A High-Fidelity Dataset of {3D} Indoor Scenes},
  author={Chandan Yeshwanth and Yueh-Cheng Liu and Matthias Nie{\ss}ner and Angela Dai},
  booktitle=ICCV,
  year={2023}
}

@unpublished{he2026sekai2,
  title={{Sekai2}: From World Exploration to Interactive World Modeling},
  author={Kang He and Wenshuo Peng and Zihui Gao and Jiaming Tan and Kaipeng Zhang and Yongtao Ge},
  note={\href{https://arxiv.org/abs/2608.09449}{arXiv:2608.09449}},
  year={2026},
  arxiv={2608.09449}
}

@unpublished{ma2026vidaforge,
  title={{VidaForge}: Open Research Infrastructure for Video Pretraining Data Recipes},
  author={Yan Ma and Jiadi Su and Zhulin Hu and Ethan Chern and Linhao Zhang and Tiantian Mi and Pengfei Liu},
  note={\href{https://arxiv.org/abs/2609.06652}{arXiv:2609.06652}},
  year={2026},
  arxiv={2609.06652}
}

@unpublished{unterthiner2018fvd,
  title={Towards Accurate Generative Models of Video: A New Metric \& Challenges},
  author={Thomas Unterthiner and Sjoerd van Steenkiste and Karol Kurach and Raphael Marinier and Marcin Michalski and Sylvain Gelly},
  note={\href{https://arxiv.org/abs/1812.01717}{arXiv:1812.01717}},
  year={2018},
  arxiv={1812.01717}
}

@inproceedings{asim2025met3r,
  title={{MEt3R}: Measuring Multi-View Consistency in Generated Images},
  author={Mohammad Asim and Christopher Wewer and Thomas Wimmer and Bernt Schiele and Jan Eric Lenssen},
  booktitle=CVPR,
  year={2025}
}

@inproceedings{zhang2018lpips,
  title={The Unreasonable Effectiveness of Deep Features as a Perceptual Metric},
  author={Richard Zhang and Phillip Isola and Alexei A. Efros and Eli Shechtman and Oliver Wang},
  booktitle=CVPR,
  year={2018}
}

@inproceedings{heusel2017fid,
  title={{GANs} Trained by a Two Time-Scale Update Rule Converge to a Local {Nash} Equilibrium},
  author={Martin Heusel and Hubert Ramsauer and Thomas Unterthiner and Bernhard Nessler and Sepp Hochreiter},
  booktitle=NIPS,
  year={2017}
}

@inproceedings{schoenberger2016colmap,
  title={Structure-from-Motion Revisited},
  author={Sch\"{o}nberger, Johannes Lutz and Frahm, Jan-Michael},
  booktitle=CVPR,
  year={2016}
}

@article{umeyama1991least,
  title={Least-Squares Estimation of Transformation Parameters Between Two Point Patterns},
  author={Umeyama, Shinji},
  journal=PAMI,
  volume={13},
  number={4},
  pages={376--380},
  year={1991}
}

@article{wang2004ssim,
  title={Image Quality Assessment: From Error Visibility to Structural Similarity},
  author={Wang, Zhou and Bovik, Alan C. and Sheikh, Hamid R. and Simoncelli, Eero P.},
  journal=TIP,
  volume={13},
  number={4},
  pages={600--612},
  year={2004}
}

@unpublished{straub2019replica,
  title   = {The {Replica} Dataset: A Digital Replica of Indoor Spaces},
  author  = {Straub, Julian and Whelan, Thomas and Ma, Lingni and Chen, Yufan and Wijmans, Erik and Green, Simon and Engel, Jakob J. and Mur-Artal, Raul and Ren, Carl and Verma, Shobhit and Clarkson, Anton and Yan, Mingfei and Budge, Brian and Yan, Yajie and Pan, Xiaqing and Yon, June and Zou, Yuyang and Leon, Kimberly and Carter, Nigel and Briales, Jesus and Gillingham, Tyler and Mueggler, Elias and Pesqueira, Luis and Savva, Manolis and Batra, Dhruv and Strasdat, Hauke M. and De Nardi, Renzo and Goesele, Michael and Lovegrove, Steven and Newcombe, Richard},
  note    = {\href{https://arxiv.org/abs/1906.05797}{arXiv:1906.05797}},
  year    = {2019},
  arxiv   = {1906.05797}
}

@unpublished{nvidia2026cosmos3,
  title={Cosmos 3: Omnimodal World Models for Physical {AI}},
  author={{NVIDIA}},
  note={\href{https://arxiv.org/abs/2606.02800}{arXiv:2606.02800}},
  year={2026},
  arxiv={2606.02800}
}

@unpublished{sun2026abot,
  title={{ABot-3DWorld 0}: A Universal World Model to Explore Any {3D} Space},
  author={Mingchao Sun and Luyang Tang and Yu Liu and Xu Yan and Zhan Li and Yunwei Zhang and Fei Yu and Zengye Ge and Yumin Liu and Jiacheng Zhang and Yongchang Zhang and Jiawei Zhang and Zhicheng Liu and Zhongxu Sun and Tianjian Ouyang and Wenzheng Chen and Shixing Yang and Nianfei Fan and Guodong Sun and Huan Li and Zheng Zhou and Yongze Li and Yingliang Peng and Mengmeng Du and Yuan Liu and Haozhe Shi and Chunnuo Gong and Chengzhen Yu and Chunxue Jia and Yang Liu and Shiying Zeng and Junnan Lai and Hang Zhang and Ning Guo and Baoquan Chen and Mu Xu and Hongyu Pan},
  note={\href{https://arxiv.org/abs/2607.11673}{arXiv:2607.11673}},
  year={2026},
  arxiv={2607.11673}
}
}

\clearpage
\setcounter{section}{0}\setcounter{figure}{0}\setcounter{table}{0}\setcounter{equation}{0}
\renewcommand{\thetable}{S\arabic{table}}\renewcommand{\theHtable}{S\arabic{table}}
\renewcommand{\thefigure}{S\arabic{figure}}\renewcommand{\theHfigure}{S\arabic{figure}}
\renewcommand{\thesection}{\Alph{section}}\renewcommand{\theHsection}{supp.\Alph{section}}
\renewcommand{\theequation}{S\arabic{equation}}\renewcommand{\theHequation}{S\arabic{equation}}
\setcounter{dbltopnumber}{3}
\renewcommand{\dbltopfraction}{0.75}
\maketitlesupplementary
\section{Render Conditioning}
\label{sec:supp-render}

\Cref{fig:adapter} shows how we feed the renders into Cosmos 3 Nano \cite{nvidia2026cosmos3}, the 16B video model that we fine-tune.
To render the point cloud, we drop the 10\% least confident points and splat the rest onto six 90° cube faces, which we resample to the equirectangular grid.
The frozen VAE encodes the renders with the circular encoding of 360Anything \cite{WuWTFBS2026}, as for all panoramas, and we split their latents into the same patches as the video.
Each video token receives the render patch at its location and the fraction of its pixels that the render covers.
A small encoder turns the two into a feature, which we concatenate with the noise level $t$ to form a per-token condition $\mathbf{c}$.
Through adaptive normalization \cite{peebles2023dit, russell2025gaia2}, $\mathbf{c}$ enters every transformer block: two zero-initialized linear layers map it to a scale $\boldsymbol{\gamma}$ and a shift $\boldsymbol{\beta}$ of the normalized hidden states, one before the self-attention and one before the feed-forward layer.
Together with the encoder, these layers form the render adapter.
The input views have no render, so we set their render patch to zero and their coverage to one, which marks them as fully known.
They have no noise level either, so that part of their condition is zero too.

\begin{figure}
    \centering
    \includegraphics[width=\linewidth]{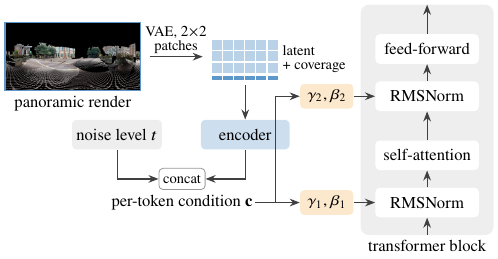}
    \vspace{-0.22in}
    \caption{\textbf{Render conditioning.}
    An encoder maps the render patch at the location of each video token and its coverage (the fraction of its pixels that the render covers) to a feature, which we concatenate with the noise level $t$ into a condition $\mathbf{c}$.
    In every transformer block, zero-initialized layers map $\mathbf{c}$ to a scale $\boldsymbol{\gamma}$ and a shift $\boldsymbol{\beta}$ for the RMSNorm layers before self-attention and feed-forward.}
    \label{fig:adapter}
\end{figure}

\begin{figure*}[t]
    \centering
    \includegraphics[width=\textwidth]{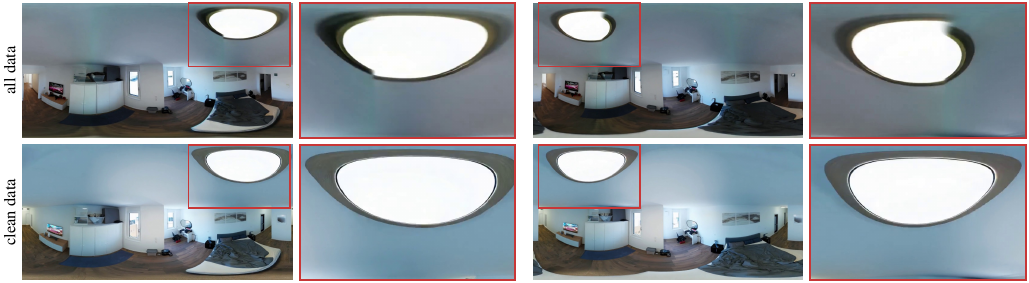}
    \vspace{-0.22in}
    \caption{\textbf{Effect of data curation.}
    Both models generate the same ScanNet++ \cite{yeshwanth2023scannetpp} scene (two frames, with zoomed crops of the ceiling lamp).
    Trained on all videos (top), the model reproduces their stitching seams, which cut and smear the rim of the lamp; trained on the curated videos (bottom), it does not.}
    \label{fig:curation}
\end{figure*}

\section{Training Data}
\label{sec:supp-data}

\parsection{Source videos.}
We split publicly available 360° videos into clips of about 10 seconds with VidaForge \cite{ma2026vidaforge}.
Many of these videos have visible artifacts, most often stitching errors and exposure seams between the camera's lenses.
We found that a model trained on them learns to reproduce these artifacts (\cref{fig:curation}).
Other videos are stored in a dual-fisheye or otherwise broken projection, contain overlays such as text or watermarks, include scene cuts, or do not cover the full 360° field of view.
We therefore checked all videos by hand and kept only the clean ones: 6,704 videos, about two thirds of the total.

\parsection{Camera poses.}
We recover the camera poses of each 360° clip with rig-based COLMAP \cite{schoenberger2016colmap}, treating four 120° perspective views of each panoramic frame as a rigid rig.
Clips in which COLMAP registers fewer than 90\% of the frames are discarded, which removes less than 5\% of them.
For the synthetic data, we use the ground-truth camera poses and depth maps instead.
In each of the 600 scenes, we plan three camera paths on an occupancy map, which lets the camera explore as much of the scene as possible while avoiding obstacles.
Along each path, we render a 360° video at 3840$\times$1920, for a total of 1,800 clips.
The synthetic scenes are disjoint from Replica \cite{straub2019replica} and from all our other test data.

\parsection{Input perspective views.}
Each sample has two to six perspective input views, cropped from frames of the clip in random directions, and these views must observe overlapping parts of the scene.
We measure this overlap with COLMAP tracks.
As in Section~3.3 (main paper), two views are connected if their shared tracks make up at least 15\% of the tracks visible in each view.
We also cap this fraction at 40\%, so that the input views stay sparse, and require at least 20 shared tracks.
The views of a sample must form a connected graph under this relation.
The input views are 640$\times$640 or 960$\times$540 crops, with a horizontal field of view sampled at random between 70° and 105°.

\parsection{Point clouds and renders.}
Given the COLMAP intrinsics and poses of the input views, camera-conditioned MapAnything \cite{keetha2026mapanything} predicts their depth, which gives us a point cloud of the scene.
A random 81-frame segment of the clip serves as the target, and we render the point cloud along its camera path.
We discard a sample if the camera poses predicted by MapAnything deviate from the COLMAP poses by more than 2° (even when conditioned on the input poses, MapAnything can still adjust them slightly), if its renders cover less than 5\% of the panorama, or if the PSNR of its renders against the target is below 22\,dB.
We compute this PSNR only on the pixels that the renders cover.

\section{Training Details}
\label{sec:supp-impl}

\begin{figure*}[t]
    \centering
    \includegraphics[width=\textwidth]{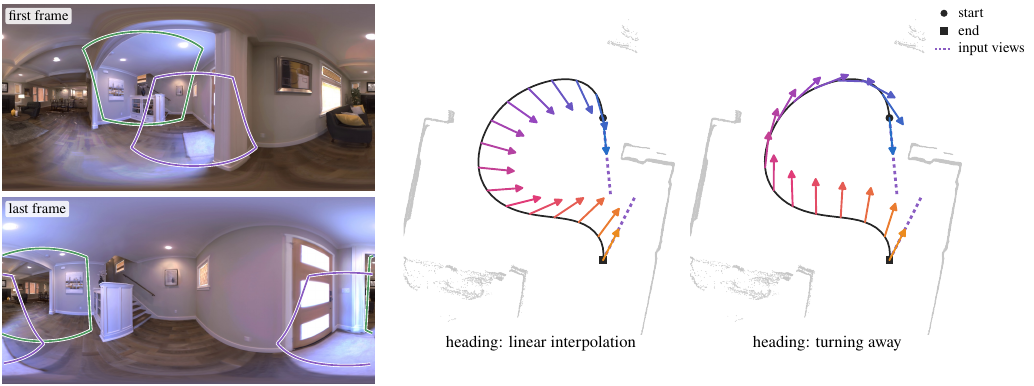}
    \vspace{-0.22in}
    \caption{\textbf{Test paths on Replica and Sekai2.}
    \emph{Left:} the first and last frames of a test video, with the four input views outlined.
    Each input view of the first frame is paired with one of the last frame (same color).
    \emph{Right:} the camera path seen from above (start $\bullet$, end $\blacksquare$), with the viewing direction over time (blue to orange), for a heading that interpolates linearly between the paired input views and for one that also turns away from them.
    The dotted lines show the directions of the input views.}
    \label{fig:eval_paths}
\end{figure*}

\parsection{Bidirectional model.}
Each training sample is an 81-frame 360° video paired with two to six input views.
Cosmos 3 Nano processes the text prompt with an understanding tower and the visual tokens with a generation tower.
We keep the understanding tower frozen and fine-tune all parameters of the generation tower together with the render adapter, which amounts to 7.3B of the 16B parameters.
In the rotary position embeddings \cite{SuALPBL2024}, the input views take consecutive positions, and the video starts at a fixed offset of 31 positions after the first input view.
This way, the positions of the video do not depend on the number of input views.
The input views serve as clean context frames without a noise-level embedding and are excluded from the loss.
In the bidirectional model, the input views and the video attend to each other.
We use AdamW with a learning rate of $3 \times 10^{-5}$ and train the bidirectional model for 5,000 iterations on 48 NVIDIA GB300 GPUs with a batch size of 48.
To enable classifier-free guidance, we drop the text prompt with probability 0.1.
At inference, we use the UniPC sampler \cite{zhao2023unipc} with 40 denoising steps and a classifier-free guidance scale of 3.

\parsection{Diffusion Forcing.}
We initialize the causal model from the bidirectional model and train it with block-causal attention over chunks of seven latent frames: each chunk attends to itself and to all previous chunks and receives its own noise level \cite{chen2024diffusionforcing}.
In the causal models, the input views attend only to the text and to each other, which lets us compute their keys and values once and cache them.
Training takes 5,000 iterations at a learning rate of $10^{-5}$.

\parsection{Self Forcing and DMD.}
The student is initialized from the Diffusion Forcing model, and both score networks from the bidirectional model.
Following Self Forcing \cite{huang2025selfforcing}, we train the student on its own chunk-by-chunk rollouts, in which it generates each chunk in four denoising steps.
Both score networks use a classifier-free guidance scale of 3.
We train for 2,000 iterations, updating the fake score network at every iteration with a learning rate of $4 \times 10^{-7}$ and the student at every fifth iteration with a learning rate of $2 \times 10^{-6}$.
The KV cache of the student holds the text prompt, the view prefix, the first chunk, and the previous chunk.
At inference, the student generates each chunk in four denoising steps without guidance.

\parsection{Perspective version.}
The perspective version of Table~5 (main paper) shares the backbone, the render adapter, the view prefix, and the training clips with \method.
Its training targets are crops of each 360° clip along a perspective camera path, at 640$\times$640 or 960$\times$540 with a horizontal field of view between 70° and 105°.
The heading of this path starts and ends in random directions and changes smoothly in between.
We render the point cloud with the same cameras, so the perspective version is conditioned on perspective renders of the same point cloud.
It trains for the same number of iterations as \method, and at inference it generates the perspective views directly.

Table~5 (main paper) shows that, with the same backbone, adapter, and training data, working in 360° is better than working in perspective.
We see two reasons for this, one in the condition and one in the output.
360° renders keep the reconstructed points in view at any heading, whereas perspective renders become mostly empty when the camera turns away from the input views.
And since the model generates the full surroundings of the camera at once, content that leaves the field of view stays consistent when it comes back within a generated clip.
Table~5 switches the condition and the output together, so it measures both effects at once.

\parsection{High-resolution model.}
We initialize the 2880$\times$1440 model of Section~4.7 (main paper) from the 1920$\times$960 model and fine-tune it for 1,000 iterations.

\section{Evaluation Details}
\label{sec:supp-eval}

\begin{figure*}[t]
    \centering
    \includegraphics[width=\textwidth]{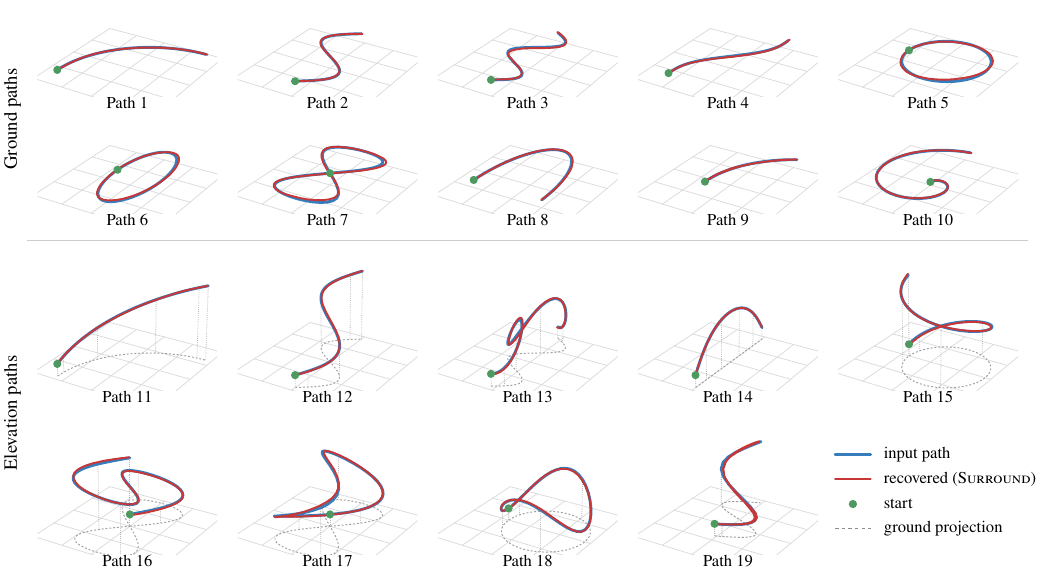}
    \vspace{-0.22in}
    \caption{\textbf{Camera paths of Table~3 (main paper).}
    Ten ground paths (1--10) and nine elevation paths (11--19) on one panorama, shown as the input path (blue) and the path recovered from \method's video (red) after Sim(3) alignment (green: start).}
    \label{fig:camera_gallery}
\end{figure*}

\parsection{Replica and Sekai2.}
From each test video, we crop four input views in random directions with a pitch of at most 30°, taking two from its first panorama and two from its last panorama (\cref{fig:eval_paths}).
Each view of the first panorama is paired with one of the last panorama, so that the two views of a pair see a common part of the scene.
We quantify this overlap as covisibility: the fraction of pixels in one view that are also visible in the other.
We compute it from the ground-truth depth on Replica \cite{straub2019replica} and from the points of the COLMAP reconstruction on Sekai2 \cite{he2026sekai2}.
To include both easy and hard cases, we sample the input views at three levels of covisibility: low (5--20\%), medium (20--40\%), and high (40--70\%).
A pair belongs to a level only if its covisibility falls within this range in both directions.
Where the video allows it, we use one set of input views per level and pool the results over all levels.

Each pair of input views defines a target path.
The camera moves along the positions of the test video, as in Section~4.1 (main paper), and its heading turns from the direction of the first view to that of the second.
The heading endpoints are random because the input views are cropped at random, but how the heading gets from one to the other is up to us, so we use three paths per pair (\cref{fig:eval_paths}).
On the linear path, the yaw and pitch simply interpolate between the two views.
On the two turning paths, the camera turns away from the views by up to $\theta = 90$° or 135° halfway along the path, before turning back.
For this, we add a yaw offset of $\theta \sin(\pi u)$ to the linear heading, where $u$ goes from 0 to 1 along the path.
These paths see regions that the input views largely missed, and much of the scene leaves the field of view and comes back later.
Each path type makes up a third of the test paths.
Paths have 61 frames, but the first and last coincide with the input views, so we score only the 59 in between.
All input and scored views are 640$\times$640 crops with a 90° field of view.
We crop the ground-truth views from the ground-truth 360° frames at 2880$\times$1440 to avoid losing resolution, and \method's views from its generated 360° frames with the same rotation and intrinsics.
The baselines generate each test view directly, at their recommended resolution closest to 640$\times$640, and we resize their outputs to 640$\times$640 if needed.
All methods get the same four input views with their reference poses (ground truth on Replica, COLMAP on Sekai2), and those that use geometry additionally receive our MapAnything point cloud of these views.
ArtiFixer \cite{LutioFCZWRSTGT2026} refines renders of a 3DGUT \cite{wu2025_3dgut} reconstruction, which we fit to the four input views and initialize with 10,000 points from this point cloud.
In total, we evaluate on 11 Replica scenes with 354 target paths and on 10 Sekai2 scenes with 150 target paths.
For FVD, we take six overlapping 16-frame clips from the scored frames of each path and compare their I3D features at 224$\times$224 with those of the ground-truth clips, which gives 2,124 clips on Replica and 900 on Sekai2.

\parsection{ScanNet++.}
We use the four ScanNet++ scenes of Zhong et al.~\cite{zhong2025taming} with their six input views.
We select test views that are at least 1\,m away from every input camera.
With farthest-point sampling, we pick up to seven of them per 30° bin of camera heading, so that the test views cover every direction around the room.
Smooth 81-frame camera paths connect the test views.
Every method generates a video along each path, and we score its frames at the test views, which gives 310 scored views.

As for Replica and Sekai2, all methods get the same six input images, and those that use geometry additionally receive our MapAnything point cloud.
The methods take and generate 864$\times$576 views, as in Section~4.1 (main paper), and we crop the views of \method from its generated 360° frames at the test cameras.
ArtiFixer again refines renders of a 3DGUT \cite{wu2025_3dgut} reconstruction, which we fit to the input images and initialize with 10,000 points from this point cloud.
For scoring, we resize all outputs to the 876$\times$584 resolution of the test images and compute PSNR, SSIM, and LPIPS.
For FID, we compare the 310 generated test views of each method with their ground truth, after resizing all images to 512$\times$512 as in ArtiFixer \cite{LutioFCZWRSTGT2026}.

\begin{table*}[t]
\centering
\caption{\textbf{360° and perspective output on all three benchmarks.}
We extend Table~5 (main paper) with FVD, and with ScanNet++, where, as in Table~1 (main paper), we report FID instead of FVD.
The perspective version (\cref{sec:supp-impl}) generates the test views directly, whereas those of \method are cropped from its 360° output.
}
\label{tab:supp_output}
\vspace{-6pt}
\setlength{\tabcolsep}{4.5pt}
\resizebox{\textwidth}{!}{%
\begin{tabular}{l cccc cccc cccc}
\toprule
& \multicolumn{4}{c}{Replica} & \multicolumn{4}{c}{Sekai2} & \multicolumn{4}{c}{ScanNet++} \\
\cmidrule(lr){2-5} \cmidrule(lr){6-9} \cmidrule(lr){10-13}
Variant & PSNR$\uparrow$ & SSIM$\uparrow$ & LPIPS$\downarrow$ & FVD$\downarrow$ & PSNR$\uparrow$ & SSIM$\uparrow$ & LPIPS$\downarrow$ & FVD$\downarrow$ & PSNR$\uparrow$ & SSIM$\uparrow$ & LPIPS$\downarrow$ & FID$\downarrow$ \\
\midrule
Perspective version & 21.05 & 0.775 & 0.308 & 23.3 & 19.66 & 0.630 & 0.342 & 79.2 & 18.05 & 0.718 & 0.383 & 72.5 \\
\method (360°) & \first 21.87 & \first 0.798 & \first 0.272 & \first 19.2 & \first 20.92 & \first 0.692 & \first 0.296 & \first 74.1 & \first 19.19 & \first 0.734 & \first 0.340 & \first 57.2 \\
\bottomrule
\end{tabular}
}
\vspace{-8pt}
\end{table*}

\begin{table*}[t]
\centering
\caption{\textbf{Results by type of test path.}
We split the Replica and Sekai2 results of Table~1 (main paper) by how the heading changes between the input views (\cref{sec:supp-eval}): it either interpolates linearly or also turns away from the input views by up to $\theta$.
Each type has 118 test paths on Replica and 50 on Sekai2.
We also show the perspective version of \method (Table~5, main paper) and the four-step autoregressive student \methodar.}
\label{tab:supp_paths}
\vspace{-6pt}
\setlength{\tabcolsep}{4.5pt}
\resizebox{\textwidth}{!}{%
\begin{tabular}{c l cccc cccc cccc}
\toprule
& & \multicolumn{4}{c}{Linear} & \multicolumn{4}{c}{Turn, $\theta = 90$°} & \multicolumn{4}{c}{Turn, $\theta = 135$°} \\
\cmidrule(lr){3-6} \cmidrule(lr){7-10} \cmidrule(lr){11-14}
& Method & PSNR$\uparrow$ & SSIM$\uparrow$ & LPIPS$\downarrow$ & FVD$\downarrow$ & PSNR$\uparrow$ & SSIM$\uparrow$ & LPIPS$\downarrow$ & FVD$\downarrow$ & PSNR$\uparrow$ & SSIM$\uparrow$ & LPIPS$\downarrow$ & FVD$\downarrow$ \\
\midrule
\multirow{8}{*}{\rotatebox[origin=c]{90}{Replica}} & FixAnything~\cite{vuong2026fixanything} & 19.76 & 0.755 & 0.348 & 65.4 & 17.79 & 0.728 & 0.408 & 84.3 & 16.39 & 0.704 & 0.453 & 99.9 \\
 & SEVA~\cite{ZhouGVVYBTRJ2025} & 19.87 & 0.752 & 0.329 & 70.6 & 18.79 & 0.744 & 0.355 & 62.6 & 17.78 & 0.725 & 0.384 & 77.5 \\
 & AnyRecon~\cite{chen2026anyrecon} & 21.68 & 0.786 & 0.296 & 54.8 & 20.68 & 0.773 & 0.326 & 67.8 & 19.96 & 0.760 & 0.351 & 86.3 \\
 & ArtiFixer-1.3B~\cite{LutioFCZWRSTGT2026} & 21.36 & 0.798 & 0.290 & 66.6 & 19.52 & 0.774 & 0.341 & 81.8 & 18.78 & 0.766 & 0.367 & 81.7 \\
 & ArtiFixer-14B~\cite{LutioFCZWRSTGT2026} & 21.88 & \first 0.812 & 0.281 & 53.6 & 20.32 & 0.792 & 0.329 & 62.1 & 19.47 & 0.781 & 0.357 & 77.6 \\
\cmidrule(lr){2-14}
 & Perspective version & 22.21 & 0.790 & \second 0.270 & \second 35.3 & 20.94 & 0.775 & \second 0.310 & 44.4 & 19.99 & 0.761 & 0.344 & 53.6 \\
 & \textbf{\method} & \first 22.71 & 0.807 & \first 0.251 & \first 34.1 & \second 21.77 & \second 0.799 & \first 0.273 & \second 37.2 & \second 21.11 & \second 0.788 & \second 0.292 & \first 42.7 \\
 & \textbf{\methodar} & \second 22.66 & \second 0.811 & \first 0.251 & \second 35.3 & \first 21.82 & \first 0.805 & \first 0.273 & \first 35.2 & \first 21.46 & \first 0.803 & \first 0.286 & \second 45.1 \\
\midrule
\multirow{8}{*}{\rotatebox[origin=c]{90}{Sekai2}} & FixAnything & 21.45 & 0.671 & 0.300 & 121.3 & 16.60 & 0.583 & 0.444 & 318.3 & 14.58 & 0.511 & 0.538 & 453.2 \\
 & SEVA & 19.43 & 0.635 & 0.356 & 230.8 & 16.99 & 0.581 & 0.419 & 260.3 & 15.32 & 0.538 & 0.474 & 343.4 \\
 & AnyRecon & 22.07 & 0.701 & 0.260 & 107.2 & 19.63 & 0.643 & 0.334 & 204.0 & 18.09 & 0.600 & 0.389 & 323.8 \\
 & ArtiFixer-1.3B & 22.64 & \second 0.737 & 0.278 & 169.6 & 19.41 & 0.669 & 0.361 & 211.4 & 17.71 & 0.621 & 0.420 & 286.5 \\
 & ArtiFixer-14B & \first 23.28 & \first 0.750 & 0.250 & 120.3 & 19.90 & 0.680 & 0.343 & 209.5 & 18.17 & 0.636 & 0.400 & 283.0 \\
\cmidrule(lr){2-14}
 & Perspective version & 21.90 & 0.686 & 0.262 & 95.9 & 19.44 & 0.627 & 0.350 & 161.1 & 17.63 & 0.577 & 0.416 & 221.4 \\
 & \textbf{\method} & \second 22.95 & 0.736 & \first 0.244 & \first 84.2 & \second 20.69 & \second 0.693 & \second 0.297 & \first 133.5 & \second 19.13 & \second 0.649 & \second 0.347 & \first 188.9 \\
 & \textbf{\methodar} & 22.89 & 0.731 & \second 0.248 & \second 89.1 & \first 21.06 & \first 0.696 & \first 0.296 & \second 134.5 & \first 19.49 & \first 0.656 & \first 0.344 & \second 192.1 \\
\bottomrule
\end{tabular}
}
\vspace{-8pt}
\end{table*}

\begin{figure}[t]
    \centering
    \includegraphics[width=\linewidth]{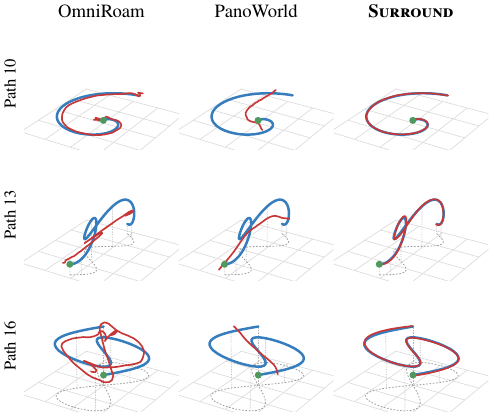}
    \vspace{-0.22in}
    \caption{\textbf{Camera paths of OmniRoam, PanoWorld, and \method.}
    We show the input (blue) and recovered (red) camera paths for paths 10, 13, and 16 of \cref{fig:camera_gallery} on the same panorama, after Sim(3) alignment (green: start).
    OmniRoam and PanoWorld deviate from the input paths, whereas \method follows them closely.}
    \label{fig:camera}
\end{figure}

\parsection{Single panorama.}
We evaluate nine camera paths of 61 frames in each of the two settings, spread over seven Replica scenes, each path with its own input panorama.
In the on-path setting, the paths start at the input panorama and include compact loops, figure eights, rising spirals, and curved walks that change the camera height.
In the off-path setting, the input panorama lies 1--2.5\,m away from the start of the path, and the camera never comes within 0.8\,m of the panorama.
To build the point cloud, we run MapAnything on 18 overlapping crops of the input panorama and render the point cloud along the path.
Matrix-3D \cite{yang2025matrix3d} generates 960$\times$480 videos, starting from the input panorama on-path and from the first render off-path.
Since OmniRoam \cite{LiuLLYWSHTZXSH2026} and PanoWorld \cite{LiZZZFLJDYQ2026} have no metric scale, we sweep their speed control, guidance scale, and prompt.
For each path, we report the setting with the highest PSNR against the ground truth, which favors both baselines.
We do not compare with Pantheon360 \cite{ChenCTLWLZPHGLWR2026}, which also conditions on point-cloud renders, because its code is not publicly available.
We resize all outputs to 960$\times$480 and score the full equirectangular frames, apart from the first one (the input panorama in the on-path setting).

\parsection{Camera controllability.}
For Table~3 (main paper), we use 30 panoramas, taken from those released with OmniRoam \cite{LiuLLYWSHTZXSH2026} and from Replica \cite{straub2019replica}.
On each panorama, we design ten ground paths at a constant camera height and nine elevation paths that also change the height, which gives 570 paths in total (\cref{fig:camera_gallery}).
Along each path, the camera orientation stays fixed.
Since each method expects its own coordinate convention and motion scale, we convert every path accordingly.
For \method, we use the six cube faces of the panorama as input views and scale each path so that its largest displacement is a fixed fraction of the median point-cloud depth.

To recover the camera poses from a generated video, we decode all 81 frames, resize them to a height of 480 pixels, and resample each frame into four overlapping 120° views, which COLMAP \cite{schoenberger2016colmap} reconstructs as a rigid rig.
We express the input camera poses relative to the first frame and fit one Sim(3) transformation \cite{umeyama1991least} to the camera centers of each video (\cref{fig:camera_gallery,fig:camera}).
We also apply the rotation of this transformation to the recovered camera orientations.
RotErr is then the mean angle between the input and recovered orientations over all frames, and ATE is the RMSE of the aligned camera centers as a percentage of the path length.
COLMAP registers 100\% of the frames of the generated videos for every method except OmniRoam, for which it registers 96.5\%.
We compute the pose errors only on the registered frames, which slightly favors OmniRoam.

\begin{table}[t]
\centering
\caption{\textbf{Multi-view consistency.}
MEt3R \cite{asim2025met3r} measures consistency between consecutive frames, where either MASt3R \cite{leroy2024mast3r} or RAFT optical flow \cite{teed2020raft} warps one frame onto the next.
We pool all test paths of Replica, Sekai2, and ScanNet++; lower is better.
}
\label{tab:supp_met3r}
\vspace{-6pt}
\setlength{\tabcolsep}{8pt}
\begin{tabular}{l cc}
\toprule
Method & MASt3R$\downarrow$ & RAFT$\downarrow$ \\
\midrule
SEVA & 0.0607 & 0.0641 \\
AnyRecon & \second 0.0559 & 0.0591 \\
ArtiFixer-1.3B & 0.0624 & 0.0649 \\
ArtiFixer-14B & 0.0566 & \second 0.0588 \\
\midrule
\textbf{\method} & \first 0.0543 & \first 0.0561 \\
\bottomrule
\end{tabular}
\vspace{-8pt}
\end{table}

\begin{table*}[t]
\centering
\caption{\textbf{\method with a second backbone, on the benchmarks of Table~1 (main paper).}
\method (14B) fine-tunes a 14B video diffusion model with the same data and training stages.
\method (16B) and \method (16B-AR) are \method and \methodar of Table~1 (main paper), which build on Cosmos 3 Nano \cite{nvidia2026cosmos3}.
AR: the four-step autoregressive students.}
\label{tab:supp_variants}
\vspace{-6pt}
\setlength{\tabcolsep}{4.5pt}
\resizebox{\textwidth}{!}{%
\begin{tabular}{l cccc cccc cccc}
\toprule
& \multicolumn{4}{c}{Replica} & \multicolumn{4}{c}{Sekai2} & \multicolumn{4}{c}{ScanNet++} \\
\cmidrule(lr){2-5} \cmidrule(lr){6-9} \cmidrule(lr){10-13}
Method & PSNR$\uparrow$ & SSIM$\uparrow$ & LPIPS$\downarrow$ & FVD$\downarrow$ & PSNR$\uparrow$ & SSIM$\uparrow$ & LPIPS$\downarrow$ & FVD$\downarrow$ & PSNR$\uparrow$ & SSIM$\uparrow$ & LPIPS$\downarrow$ & FID$\downarrow$ \\
\midrule
\method (14B) & 21.58 & 0.797 & 0.283 & \first 17.7 & 20.72 & 0.685 & \second 0.299 & 78.8 & \first 19.44 & \first 0.745 & \second 0.337 & \first 56.4 \\
\method (14B-AR) & 21.25 & 0.797 & 0.274 & 23.6 & 20.66 & 0.688 & 0.307 & 89.7 & 18.59 & 0.728 & 0.351 & 64.4 \\
\midrule
\method (16B) & \second 21.87 & \second 0.798 & \second 0.272 & 19.2 & \second 20.92 & \second 0.692 & \first 0.296 & \first 74.1 & \second 19.19 & 0.734 & 0.340 & \second 57.2 \\
\method (16B-AR) & \first 21.98 & \first 0.807 & \first 0.270 & \second 19.1 & \first 21.15 & \first 0.694 & \first 0.296 & \second 76.1 & 19.01 & \second 0.741 & \first 0.336 & 60.2 \\
\bottomrule
\end{tabular}
}
\vspace{-8pt}
\end{table*}

\section{Additional Results}
\label{sec:supp-results}

\begin{figure*}[t]
    \centering
    \includegraphics[width=\textwidth]{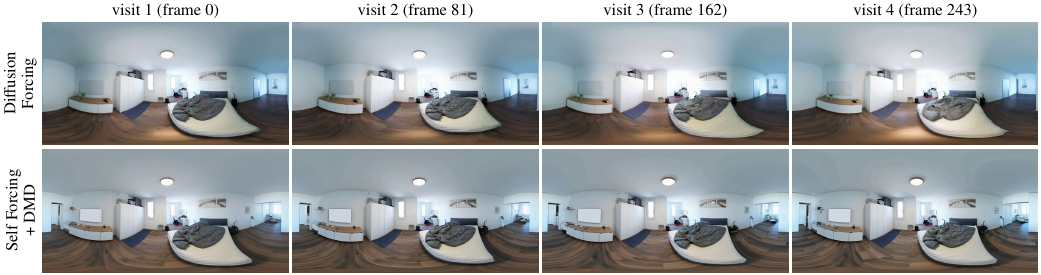}
    \vspace{-0.22in}
    \caption{\textbf{Consistency in autoregressive rollout.}
    The camera returns to the same pose every 81 frames, so all four visits share the same camera pose and point-cloud render.
    Diffusion Forcing accumulates errors, whereas the four-step student (Self Forcing + DMD) stays consistent.
    Note how the bed cover changes across the visits of Diffusion Forcing.}
    \label{fig:long}
\end{figure*}

\parsection{Perspective version on all benchmarks.}
\Cref{tab:supp_output} extends Table~5 (main paper) with FVD and with ScanNet++, where the perspective version generates the test views directly at 864$\times$576.
\method outperforms its perspective version on every metric and dataset.

\parsection{Results by type of test path.}
\Cref{tab:supp_paths} splits the Replica and Sekai2 results of Table~1 (main paper) by the type of test path (\cref{sec:supp-eval}).
The gain of \method over the baselines grows in both PSNR and LPIPS as the camera turns further away from the input views.
On Replica, for example, \methodar improves over the best baseline by 0.8\,dB of PSNR and 0.030 of LPIPS on linear paths, and by 1.5\,dB and 0.065 for turns of up to 135°.
Sekai2 shows the same trend, and the FVD gap to the baselines widens in the same way.
Both of our models lose the least PSNR and LPIPS as the camera turns.
A perspective method only generates what the target view sees.
Once that view turns toward regions that the input views largely missed, its renders are mostly empty (\cref{sec:supp-impl}), and it has to invent the content with little spatial context.
The 360° renders of \method keep the reconstructed points in view at any heading.
So \method generates the missed regions together with the known parts of the scene and keeps them consistent with the input views.
This is exactly the case we built \method for.
The perspective version of \method controls for the backbone and training data.
On Replica, \method leads it by 0.5\,dB of PSNR and 0.019 of LPIPS on linear paths, and by 1.1\,dB and 0.052 for turns of up to 135°.
This lead grows in the same way on Sekai2.

On linear paths, the heading stays between those of the input views, so the renders cover much of each target view.
The task is closer to fixing render artifacts, the setting that perspective methods are designed for.
On these paths of Sekai2, ArtiFixer-14B reaches a higher PSNR and SSIM than \method.
Unlike the perspective methods, \method does not generate the test views directly: it generates equirectangular frames, from which we crop its test views.
This crop resamples the pixels: a 90° view of a 1920$\times$960 frame spans only 480 pixels, which we upsample to 640.
Despite this disadvantage, \method stays within 0.4\,dB of ArtiFixer-14B in PSNR, and both of our models have a lower LPIPS and FVD than every baseline on these paths.

\parsection{Multi-view consistency.}
\Cref{tab:supp_met3r} measures the multi-view consistency of the generated videos with MEt3R \cite{asim2025met3r}.
MEt3R warps each frame onto the next, with MASt3R \cite{leroy2024mast3r} or with RAFT optical flow \cite{teed2020raft}, and compares the DINO features of the two frames where they overlap.
Pooled over all test paths of the three datasets, \method is the most consistent method with both ways of warping.

\parsection{A second backbone.}
We fine-tuned a 14B video diffusion model with the same data and training stages, which we denote by \method (14B) in \cref{tab:supp_variants}.
It conditions on the input views and the renders differently from \method.
The input views enter through its image-to-video conditioning, as clean latents marked by a mask of ones.
The renders take the place of its conditioning video: the patch embedding receives the channel-wise concatenation of the noisy latents, a mask that is zero for all video frames, and the latents of the renders.
At inference, we use 40 denoising steps and a classifier-free guidance scale of 5, and the autoregressive students follow the same recipe as those of \method.
\Cref{tab:supp_variants} shows that the bidirectional \method (14B) and \method perform similarly on all three datasets.
The 14B autoregressive student, however, loses more against its bidirectional model than the 16B student does: for example, FVD on Sekai2 rises from 78.8 to 89.7 (from 74.1 to 76.1 for 16B).

\parsection{Long rollouts.}
To test long rollouts, we generate 249 frames, about three times the training length, along a path that returns to the same pose every 81 frames (\cref{fig:long}).
Diffusion Forcing slowly accumulates errors.
The four-step student does not: it stays consistent over the whole rollout, although its KV cache holds only the text prompt, the view prefix, the first chunk, and the previous chunk.

\section{Qualitative Results}
\label{sec:supp-qual}

\Cref{fig:supp_qual,fig:supp_qual2} show more high-resolution 360° videos from the model of Section~4.7 (main paper), which we fine-tune at 2880$\times$1440.
The number of input images ranges from one to eight, although we train with two to six input views.
All input images are real photos, so these scenes come close to the casual captures that motivate our work.

\begin{figure*}[p]
    \centering
    \includegraphics[width=\textwidth]{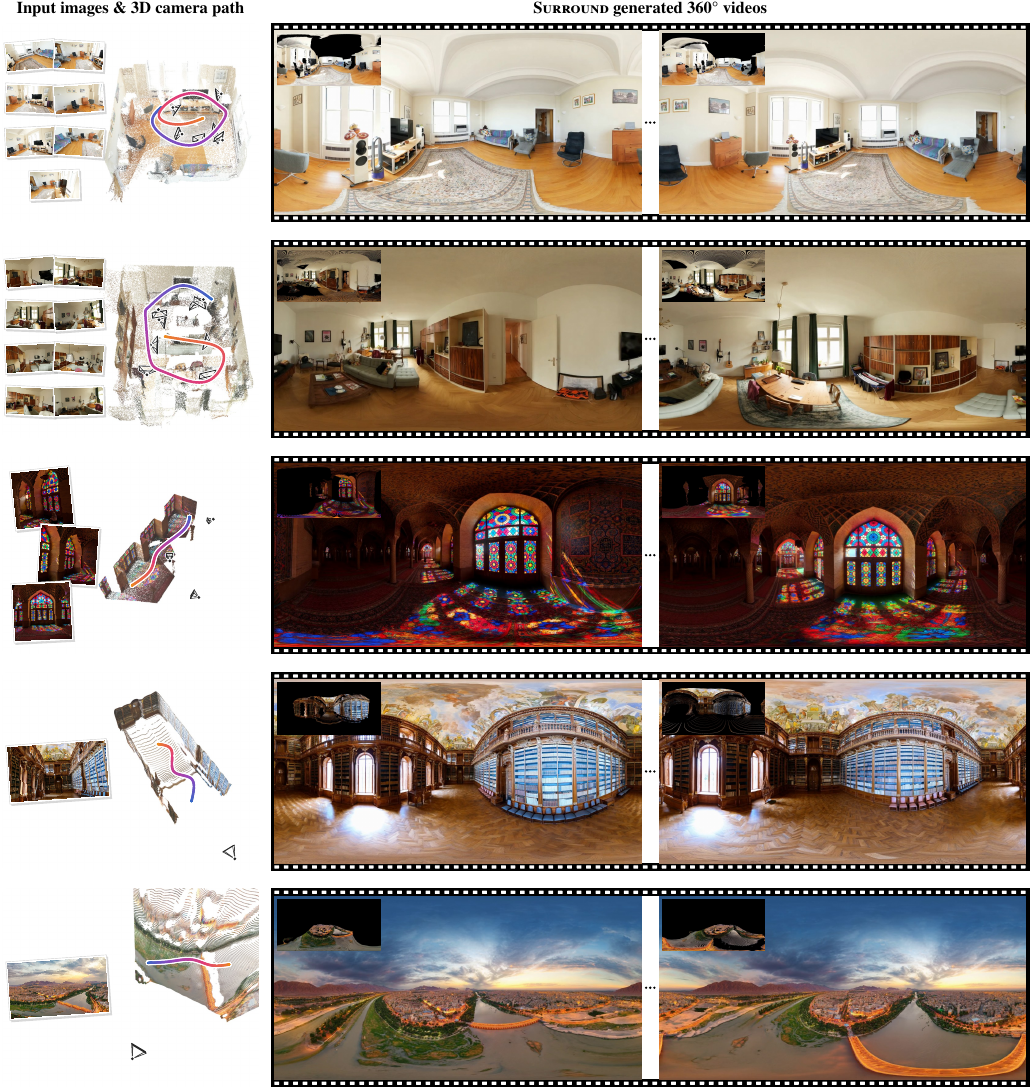}
    \vspace{-0.2in}
    \caption{\textbf{High-resolution (2880$\times$1440) 360° videos generated by \method from one or more input images.}
    For each scene, we show the input images and the camera path through the reconstructed point cloud (left), the camera path colored from start to end, and two frames of the generated video, each with its point-cloud render (black: not covered) in the top-left corner (right).}
    \label{fig:supp_qual}
\end{figure*}

\begin{figure*}[p]
    \centering
    \includegraphics[width=\textwidth]{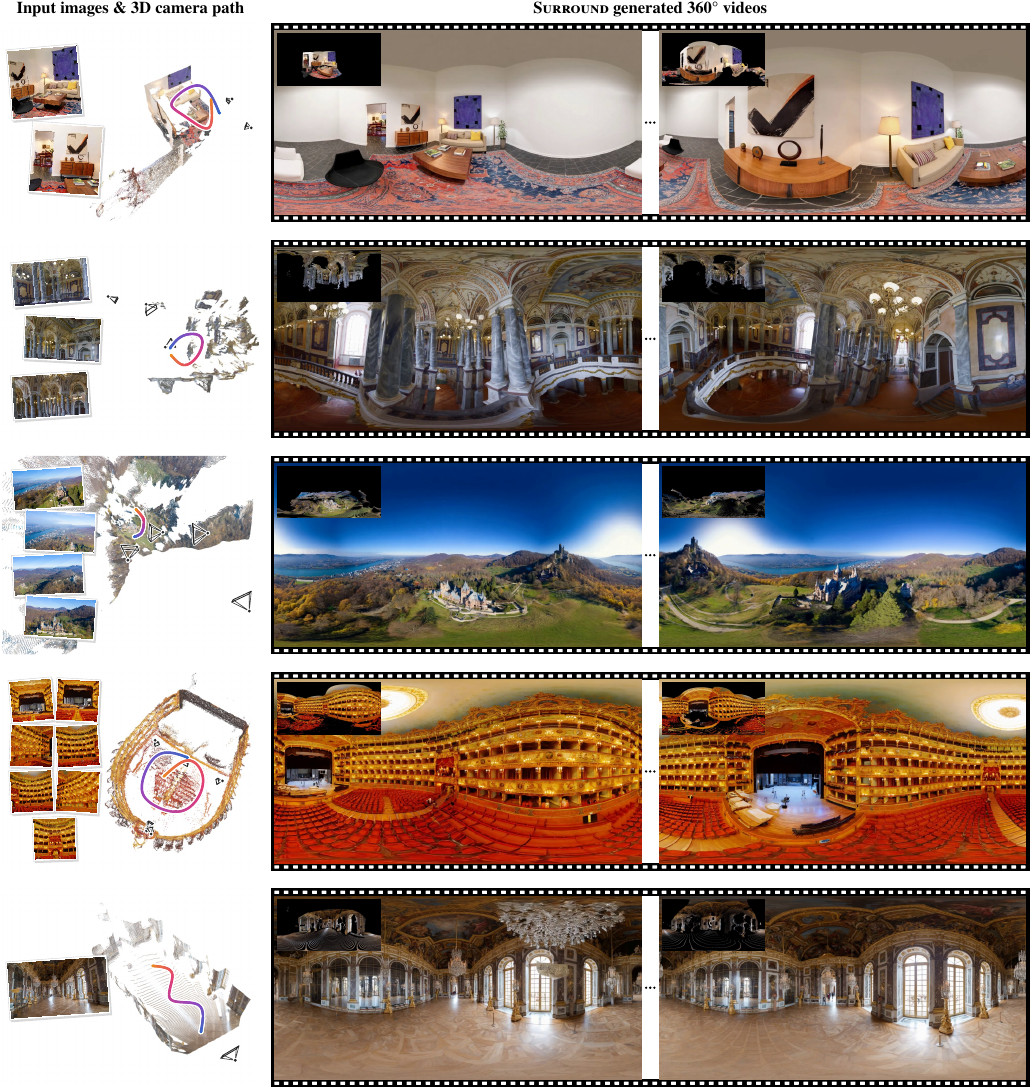}
    \vspace{-0.2in}
    \caption{\textbf{More high-resolution (2880$\times$1440) 360° videos generated by \method.}
    Layout as in \cref{fig:supp_qual}.}
    \label{fig:supp_qual2}
\end{figure*}

\end{document}